\documentclass[11pt]{article}
\usepackage{acl}

\usepackage{fontspec}
\usepackage{amsmath,amssymb,latexsym}
\usepackage{graphicx,xcolor}
\usepackage{booktabs}
\usepackage{multirow}
\newcommand{\baseval}[1]{{\color{black!55}#1}}
\newcommand{\paperfigure}[3]{%
  \IfFileExists{figures/#1.pdf}{%
    \includegraphics[width=\linewidth,height=#2,keepaspectratio]{figures/#1.pdf}%
  }{%
    \fbox{\begin{minipage}[c][#2][c]{0.94\linewidth}\centering
      \textbf{图片占位：\texttt{\detokenize{#1.pdf}}}\\[1ex]#3
    \end{minipage}}%
  }%
}

\title{VeilGRPO: Observation-Masked GRPO for\\Robust Multi-Turn LLM Agents}

\author{
Jianwei Sun, {\bf Jiaxuan Xie}, {\bf Shichen Yang}, {\bf Wenhui Luo} \\ {\bf Yifeng He}, {\bf Xuan Ji}, {\bf Blaze Zhang}, {\bf Jianqiang Wei} \\
Anker Innovations\\
Beijing, China
}

\begin{document}
\maketitle
\begin{abstract}
Omission, truncation, and compression of historical tool results alter the decision basis of LLM agents in multi-turn interaction tasks, whereas GRPO training under full observation does not optimize for these conditions. We propose VeilGRPO, which samples full-context trajectories and, at the update stage, randomly masks input tool observations and excludes the immediately following response from the loss—without extra environment interaction. A gradient decomposition of the masked-view update explains the complementarity of observation masking and next-response filtering, and three-seed ablations show that masking alone is unreliable across environments, while their combination is above standard GRPO in 14 of the 16 ablation conditions. On WebShop, ALFWorld, ScienceWorld, and DeepSearch multi-hop QA, VeilGRPO outperforms the baseline under full observation in most cases and substantially improves robustness under missing history: when only the latest tool observation is retained, WebShop's success rate rises from 2.20\% to 44.40\%; when only the latest interaction step is retained, ALFWorld rises from 16.42\% to 63.43\%. The gains also generalize to perturbations unseen during training—summary compression and missing newly-arrived feedback. In all 40 conditions where the baseline drops $\geq 10$ percentage points, VeilGRPO drops less. 
\end{abstract}

\section{Introduction}
\label{sec:introduction}

LLM agents perform multi-turn interaction tasks such as web navigation and retrieval-augmented QA through tool calls and environment feedback, and reinforcement learning (RL) enables them to improve their behavior based on task outcomes \citep{jin2025searchr1,wei2025webagentr1}. Group Relative Policy Optimization (GRPO), an RL method, constructs advantages from the relative rewards of multiple trajectories sampled for the same task, enabling efficient outcome-based training \citep{shao2024deepseekmath}. 

However, RL for LLM agents faces a discrepancy in information visibility between training and inference: when training, the policy is updated under full observation, but at inference, historical tool results that later decisions depend on are often degraded by timeouts, partial returns, or cost-driven truncation and compression, so part of the information they carry is lost.
 This work therefore studies how to reuse existing full interaction trajectories and alter the GRPO training context to improve task performance when historical tool observations are missing.

\begin{figure*}[t]
    \centering
    \includegraphics[width=\textwidth]{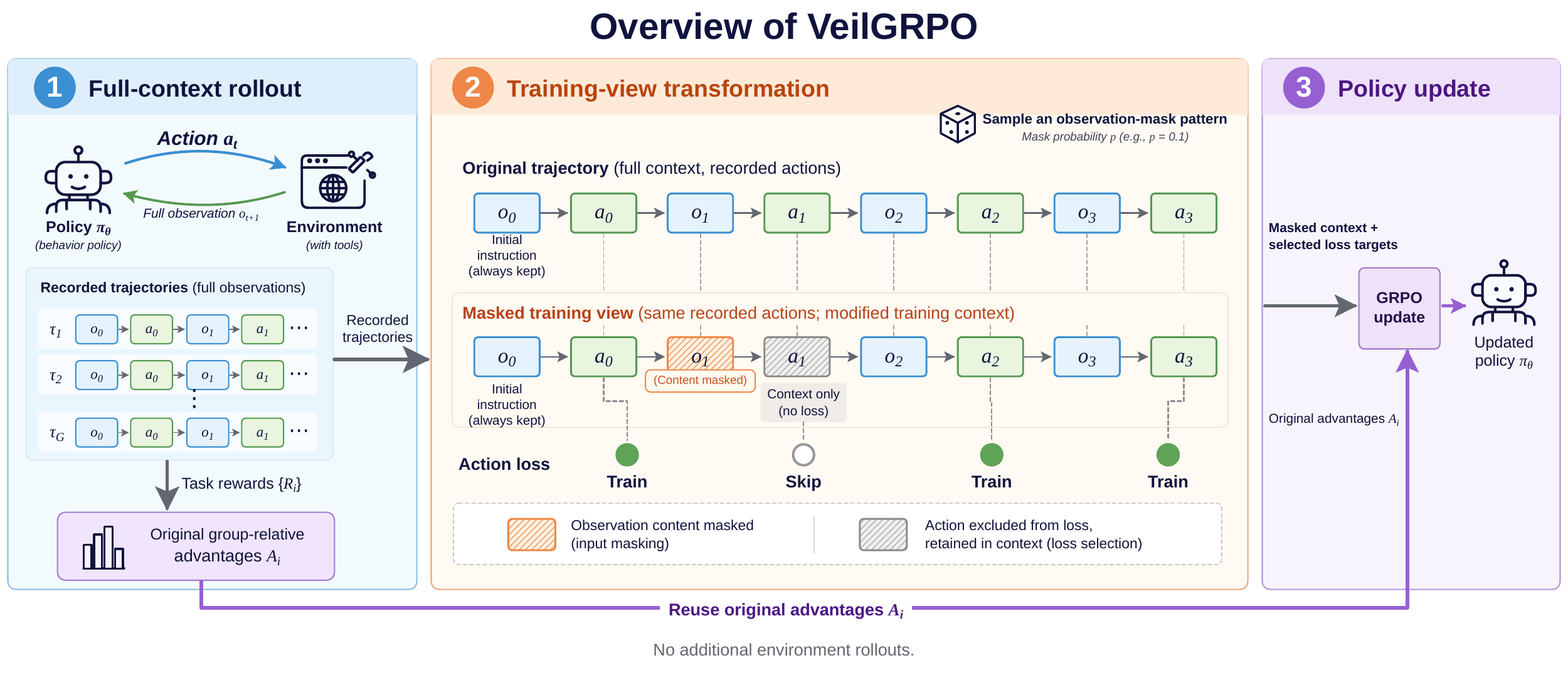}
    \caption{
Overview of VeilGRPO.
(1) The agent samples trajectories under full observation and computes group-relative advantages from the task rewards.
(2) Only at the policy update stage, tool observations are randomly masked and the next response is excluded from the loss.
The figure illustrates masking $o_1$: $a_1$ is excluded from the loss but retained in the history for subsequent responses.
(3) The GRPO update uses the degraded view and the original group-relative advantage.
The entire process reuses existing trajectories, no separate rollouts required.
}
    \label{fig:method}
\end{figure*}

Accordingly, VeilGRPO uses trajectories sampled with full context and randomly masks tool observations only at the GRPO update stage, providing the learning signal under degraded contexts. However, masking an observation removes the basis for the response that immediately follows it. GRPO does not account for this: its group-relative advantage is trajectory-level, so a successful trajectory's positive advantage still reinforces the response whose basis was removed, teaching the model to reproduce it without its basis. To address this, we further adopt next-response filtering: the response immediately following each masked observation is excluded from the loss, so the model is never trained to reproduce it. The full pipeline is illustrated in Figure~\ref{fig:method}.

Across four multi-turn environments (WebShop, ALFWorld, ScienceWorld, and
DeepSearch multi-hop QA) and 105 perturbation conditions, VeilGRPO
improves full-observation performance in most cases and robustness under
missing history and unseen perturbations---on WebShop, the success rate
rises from 2.20\% to 44.40\% when only the latest tool observation is
retained. Ablations attribute these gains to the complementarity of
masking and filtering (Section~\ref{sec:analysis_ablation}).

Our contributions are as follows:
\begin{itemize}
    \item We propose VeilGRPO, which reuses existing trajectories for training under degraded observations via update-stage tool-observation masking and next-response filtering.
    \item We show that the degraded-view update is signed distillation weighted by task outcome rather than a fixed consistency penalty, and express its difference from full-observation GRPO as filtering and masking terms that explain the ablation.
    \item We evaluate robustness across four multi-turn environments and diverse perturbation conditions, showing that the gains transfer to perturbation modes unseen during training.
\end{itemize}


\section{Related Work}
\label{sec:related_work}

\paragraph{Multi-turn agent reinforcement learning.}
Following ReAct \citep{yao2023react}, multi-turn LLM agents interleave reasoning and action and are trained with outcome-reward RL on tasks such as retrieval and web interaction (e.g., Search-R1 and WebAgent-R1 \citep{jin2025searchr1,wei2025webagentr1}). Such multi-turn training faces stability and credit assignment challenges \citep{wang2025ragen,wang2026ragen2,feng2025gigpo}. Policy optimization options include PPO, DAPO, and GSPO \citep{schulman2017ppo,yu2025dapo,zheng2025gspo}; we adopt GRPO but mask observations at the update stage. This input masking differs from observation loss masking: the latter merely excludes tool tokens from the loss, whereas VeilGRPO removes observations from the conditioning context.

\paragraph{Context management.}
During rollout, context management alters the visible context through omission, summarization, or memory editing; however, the shortened context reduces cost but removes useful basis, which may impair task performance \citep{lindenbauer2025complexity,zhang2026stale}. DeepMiner, SUPO, and MemAct incorporate dynamic windows, summarization, and memory editing into policy training \citep{tang2025deepminer,lu2025supo,zhang2025memact}, while ECHO reconstructs the context from memory with source indices \citep{xie2026echo}. Agent-Omit learns to adaptively omit reasoning and observations, retaining the pre-omission local context for training \citep{ning2026agentomit}; we compare against its observation-omission variant on WebShop in Section~\ref{sec:main_results}. These methods manage context at the rollout stage, whereas VeilGRPO rolls out under full context and constructs the degraded view only at the policy update stage.

\paragraph{Observation augmentation and information dependency.}
Another line of work augments observations or imposes cross-view
consistency regularization: DrQ and RAD reuse experience through image
augmentation in pixel-input RL \citep{kostrikov2020drq,laskin2020rad},
DrAC adds a policy-and-value consistency constraint
\citep{raileanu2021drac}, and InfoPO turns the information gain between
subsequent action distributions under actual and counterfactual masked
feedback into a learning signal \citep{kong2026infopo}. Because entities,
options, and state in tool feedback may serve as the basis for subsequent
actions, VeilGRPO directly reuses the original group-relative advantage
in the degraded view and mitigates the target mismatch through
next-response filtering, without any cross-view consistency loss or
information-gain signal.

\section{Method}
\label{sec:method}

VeilGRPO samples trajectories with full context and masks tool observations at update time and filters the response immediately following each masked observation, reusing the reward and advantage computed from the original trajectory. Figure~\ref{fig:method} illustrates this pipeline. The equations below define the core objective; the probability correction used in some of the training runs is described in Appendix~\ref{sec:probability_correction}.

\subsection{Full-context rollout}
\label{sec:method_rollout}

First, we sample trajectories under full observation, obtain the task rewards from the trajectory outcomes, and compute group-relative advantages from these rewards. 

Specifically, given an instruction $x$, an interaction trajectory is
$\tau=(o_0,a_0,\ldots,o_{T-1},a_{T-1})$,
where $o_t$ is an environment observation or prompt message,
and $a_t=(y_{t,1},\ldots,y_{t,n_t})$
is the full response generated subsequently, containing reasoning text and tool calls.
Let $h_0=(x,o_0)$, and for $t\ge1$,
$h_t=(x,o_0,a_0,\ldots,a_{t-1},o_t)$;
the policy generates responses according to
$\pi_\theta(a_t\mid h_t)
=\prod_j\pi_\theta(y_{t,j}\mid h_t,y_{t,<j})$.
For the same task, $G$ trajectories are sampled with rewards
$\{R_i\}_{i=1}^{G}$,
and GRPO constructs the group-relative advantage \citep{shao2024deepseekmath}:
\begin{equation}
    A_i=\frac{R_i-\bar R}{\sigma_R+\varepsilon},
    \qquad
    \bar R=\frac{1}{G}\sum_{k=1}^{G}R_k,
    \label{eq:group_advantage}
\end{equation}
where $\sigma_R$ is the standard deviation of the group rewards
and $\varepsilon$ is a numerical stability constant.
Generated tokens within the same trajectory share $A_i$; $A_u$ is used for the advantage of the trajectory containing token $u$; 
environment observations serve only as input, not as prediction targets.
The clipped surrogate is $\phi(r,A)=\min\!\left(rA,\operatorname{clip}(r,1-\epsilon,1+\epsilon)A\right)$ with clipping threshold $\epsilon$ \citep{schulman2017ppo}.

\subsection{Training-view transformation}
\label{sec:method_masking_filtering}

On the rollout trajectories, we apply observation masking and construct the loss mask through next-response filtering: the former simulates degraded contexts, while the latter prevents responses lacking contextual basis from being incorrectly reinforced.

\paragraph{Observation masking.}
Elements in the masking candidate set $\mathcal E(\tau_i)$ are observation-level units. A candidate should have role \texttt{tool} and position $t\ge1$; the task instruction, initial observation, no-tool-call reminders provided under the \texttt{user} role, and model responses are never masked.

Each candidate observation is independently selected with probability $p$: the mask flag $m_{i,t}\in\{0,1\}$, indicating whether the observation at turn $t$ of trajectory $i$ is masked, follows $m_{i,t}\sim\operatorname{Bernoulli}(p)$ at candidate positions and is fixed to $0$ at non-candidate positions. If masked, the observation's content is replaced with \texttt{[content omitted]}.

Each update draws one masking pattern per trajectory, held fixed in all later turns.
Denote the replaced observation by $\tilde o_{i,t}$ and the history by $\tilde h_{i,t}$;
the full and masked token conditioning are respectively
$c_{i,t,j}=(h_{i,t},y_{i,t,<j})$ and
$\tilde c_{i,t,j}=(\tilde h_{i,t},y_{i,t,<j})$.
The masking stage only reuses the trajectories produced at rollout, without re-generating responses or re-computing rewards.

\paragraph{Next-response filtering.}
VeilGRPO excludes those responses from loss that immediately follow masked observations, which is termed next-response filtering.
Such responses are excluded from the loss regardless of the sign of the advantage.

Let $b_{i,t,j}\in\{0,1\}$ be the base flag for the $j$-th token of the response at turn $t$ in trajectory $i$: it is $0$ when the token belongs to an observation and $1$ when it belongs to a response. The retention flag $s_{i,t,j}$, which determines whether a token is retained among the training targets after next-response filtering, is then given by
\begin{equation}
    s_{i,t,j}=b_{i,t,j}(1-m_{i,t}),
    \label{eq:filtering}
\end{equation}
i.e., the token is retained as a training target only when its immediately preceding observation is unmasked ($m_{i,t}=0$).

The motivation for next-response filtering is that the next response often directly uses the information in the preceding observation (e.g., copying a product ID); filtering prevents the model from being reinforced when its basis is insufficient.
It should be noted that the excluded responses are still retained in the subsequent history.

\subsection{Policy update}
\label{sec:method_policy_update}

Policy update uses the advantage $A_i$ obtained at rollout, computes the probability ratio on the masked trajectory (the degraded view $\tilde c$), and constructs the training objective according to the loss mask $s$.

The probability ratio between the new and old policies is computed under the same degraded view:
\begin{equation}
    \tilde r_{i,t,j}(\theta;M)=
    \frac{
        \pi_\theta(y_{i,t,j}\mid\tilde c_{i,t,j})
    }{
        \pi_{\theta_{\mathrm{old}}}
        (y_{i,t,j}\mid\tilde c_{i,t,j})
    }.
    \label{eq:masked_ratio}
\end{equation}
For a fixed batch $\mathcal B=\{\tau_i\}_{i=1}^{B}$ and masking pattern set $M$,
each trajectory's advantage is computed within its task group.
Let $K_i(M)=\sum_{t,j}s_{i,t,j}(M)$;
averaging over retained tokens within each trajectory
and then over trajectories in the batch yields
\begin{equation}
\begin{aligned}
    &\widehat J_{\mathrm{Veil}}(\theta;\mathcal B,M)\\
    &\quad=
    \frac{1}{B}\sum_{i=1}^{B}
    \frac{
        \sum_{t,j}s_{i,t,j}(M)\,
        \phi(\tilde r_{i,t,j}(\theta;M),A_i)
    }{
        \max(K_i(M),1)
    }.
\end{aligned}
    \label{eq:veil_objective}
\end{equation}
When $K_i=0$, the trajectory contributes zero,
and the batch denominator $B$ remains unchanged.
The masking pattern, retention flags, advantages, and old-policy probabilities are all treated as constants;
gradients propagate only through the new-policy probabilities.
The core loss is $\mathcal L_{\mathrm{core}}=-\widehat J_{\mathrm{Veil}}$;
actual training updates parameters using the probability correction
described in Appendix~\ref{sec:probability_correction} together with the optimization configuration.
The gradient of this objective is not guaranteed to be an unbiased estimate of the expected return under degraded interaction.


\begin{table*}[t!]
\centering
\small
\setlength{\tabcolsep}{6pt}
\renewcommand{\arraystretch}{1.12}
\begin{tabular}{llr rrrr rr r}
\toprule
 & & & \multicolumn{4}{c}{history omission} & \multicolumn{2}{c}{context compression} & feedback degradation \\
\cmidrule(lr){4-7}\cmidrule(lr){8-9}\cmidrule(lr){10-10}
Setting & Method & Clean & E70H & T1 & T3 & W1 & B05K & S1 & E30A \\
\midrule
WebShop & \baseval{Base} & \baseval{23.80} & \baseval{24.40} & \baseval{20.40} & \baseval{22.00} & \baseval{20.20} & \baseval{19.40} & \baseval{18.80} & \baseval{23.60} \\
{\footnotesize\color{black!55}4B} & A   & 47.20 & 41.60 & 2.20 & 33.20 & 0.00 & 8.40 & 13.20 & 43.80 \\
\baseval{(n=500)} & C10 & \textbf{49.80} & \textbf{48.00} & \textbf{44.40} & \textbf{50.40} & \textbf{18.20} & \textbf{45.00} & \textbf{44.40} & \textbf{46.80} \\
\midrule
ALFWorld & \baseval{Base} & \baseval{27.61} & \baseval{22.39} & \baseval{19.40} & \baseval{22.39} & \baseval{1.49} & \baseval{25.37} & \baseval{41.79} & \baseval{22.39} \\
{\footnotesize\color{black!55}4B} & A   & 100.00 & 94.78 & 87.31 & 85.82 & 16.42 & 87.31 & 94.78 & 94.03 \\
\baseval{(n=134)} & C10 & 97.01 & 94.03 & 85.82 & \textbf{91.04} & \textbf{63.43} & \textbf{92.54} & 94.03 & 93.28 \\
\midrule
ScienceWorld & \baseval{Base} & \baseval{13.67} & \baseval{6.00} & \baseval{3.33} & \baseval{7.00} & \baseval{2.00} & \baseval{8.33} & \baseval{9.33} & \baseval{4.00} \\
{\footnotesize\color{black!55}4B} & A   & 63.67 & 56.33 & 48.67 & 55.67 & 11.33 & 58.00 & 60.67 & 51.67 \\
\baseval{(n=300)} & C10 & \textbf{66.00} & \textbf{63.33} & \textbf{54.33} & \textbf{60.67} & \textbf{16.00} & \textbf{63.33} & \textbf{66.33} & \textbf{58.33} \\
\midrule
DeepSearch-MH & \baseval{Base} & \baseval{31.78} & \baseval{28.22} & \baseval{24.89} & \baseval{31.33} & \baseval{11.89} & \baseval{26.56} & \baseval{30.78} & \baseval{26.78} \\
{\footnotesize\color{black!55}4B} & A   & 41.11 & 40.22 & 40.67 & 41.22 & 33.67 & 39.89 & 39.00 & 34.44 \\
\baseval{(n=900)} & C10 & \textbf{41.33} & \textbf{41.56} & 39.89 & 41.11 & \textbf{35.78} & \textbf{40.22} & \textbf{40.56} & \textbf{37.22} \\
\midrule
WebShop & \baseval{Base} & \baseval{31.00} & \baseval{28.20} & \baseval{22.80} & \baseval{30.40} & \baseval{17.60} & \baseval{23.80} & \baseval{23.80} & \baseval{30.00} \\
{\footnotesize\color{black!55}9B} & A   & 45.20 & 42.60 & 0.00 & 39.80 & 0.00 & 9.60 & 10.00 & 42.80 \\
\baseval{(n=500)} & C10 & \textbf{52.40} & \textbf{50.60} & \textbf{44.80} & \textbf{50.00} & \textbf{13.40} & \textbf{45.40} & \textbf{45.60} & \textbf{47.20} \\
\bottomrule
\end{tabular}
\caption{Task success rate (\%) at the final iter99 checkpoint. Bold indicates that C10 outperforms A. Base denotes the pre-training base model (Qwen3.5-4B/9B, without reinforcement learning), evaluated under the same protocol. A is full-observation GRPO; C10 adds observation masking ($p=0.1$) and next-response filtering. Clean denotes no perturbation; E70H, T1, T3, W1, B05K, S1, and E30A are perturbation conditions, defined in Section~\ref{sec:experimental_setup} (full parameters in Table~\ref{tab:perturbation_protocol}). All other conditions appear in Appendix~\ref{sec:extended_results}. }
\label{tab:main_results}
\end{table*}

\section{Experiments}
\label{sec:experiments}

\subsection{Experimental setup}
\label{sec:experimental_setup}

\paragraph{Tasks and models.}
We train Qwen3.5-4B on WebShop~\citep{yao2022webshop} (web shopping), ALFWorld~\citep{shridhar2021alfworld} (household tasks), ScienceWorld~\citep{wang2022scienceworld} (science experiments), and DeepSearch (retrieval-augmented QA), and additionally train Qwen3.5-9B on WebShop. The evaluation task counts are 500, 134, 300, and 900, respectively; ALFWorld uses its \texttt{valid\_unseen} split (a held-out test set of unseen environments), and DeepSearch-MH, the multi-hop evaluation subset of DeepSearch, comprises 300 questions each from HotpotQA~\citep{yang2018hotpotqa}, 2WikiMultihopQA~\citep{ho2020twowiki}, and MuSiQue~\citep{trivedi2022musique}. Data splits and deduplication checks are in Appendix~\ref{sec:data_splits}.

\paragraph{Training, ablation and evaluation.}
The baseline A is full-observation GRPO. To determine the contributions of masking and filtering and to choose the masking probability, we first run component ablations: M10 masks each candidate observation with probability $p=0.1$ but does not filter the following response; S10 filters the response immediately following each observation selected by the same mask draw but leaves the observations unmasked, which means no context change; and C10 does both. In parallel, we contrast the masking probability across C05/C10/C20 at $p=0.05/0.1/0.2$. On WebShop we additionally train the context-omission baseline Agent-Omit \citep{ning2026agentomit}.

All configurations are initialized from the same base model, sample 8 trajectories per task with 16 tasks per batch, and train for 100 updates at a learning rate of $10^{-6}$. All evaluations use the final iter99 checkpoint, with generation temperature 0 and a context limit of 32,768 tokens. The component ablation uses three training seeds (1, 2, and 3); the main experiments use seed 2 for cost reasons. Execution configurations are in Appendix~\ref{sec:execution_config}.

\paragraph{Perturbation protocol.}
At evaluation, perturbations alter the context the agent actually sees, independently of training-time masking and often harsher. Three families are used. \emph{History omission} hides older tool observations: E70H masks 70\% of them, T3 keeps only the latest three turns', and the headline T1 keeps only the latest turn's; W1 further deletes older responses, retaining only the latest ``response--feedback'' pair. \emph{Context compression} truncates or summarizes older observations: B05K enforces a 500-token tool-message budget, and S1 replaces observations older than one turn with a model-generated summary. \emph{Feedback degradation} corrupts new feedback or fails the action: E30A hides 30\% of newly arriving observations; Pnoise, Ptrunc, Pstale and Pfail are defined in Appendix Table~\ref{tab:perturbation_protocol}.

\paragraph{Metrics and statistics.}
We report full task success rate; partial completion does not count as success (success criteria in Appendix~\ref{sec:success_rules}). Compared methods are paired by task ID, and a task-level bootstrap with 20,000 resamples estimates the 95\% interval of the success-rate difference. The intervals are pointwise, with no multiple-comparison correction (Appendix~\ref{sec:statistics_interpretation}).

\subsection{Ablation study}
\label{sec:analysis_ablation}

\begin{figure*}[t]
\centering
\includegraphics[width=\textwidth]{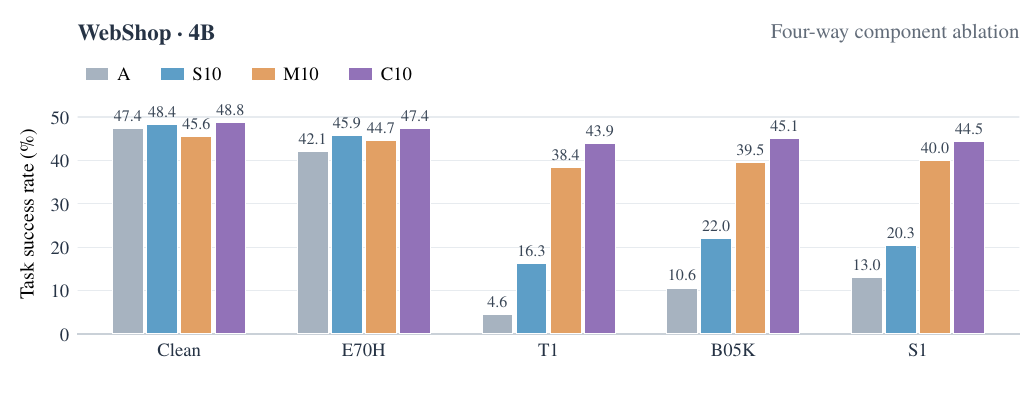}
\caption{Four-group component ablation on WebShop 4B (three-seed mean success rate). A: full-observation GRPO; M10: masks tool observations only; S10: filters the next response only; C10: both. Conditions: Clean (no perturbation), E70H (70\% of old observations masked), T1 (only the latest turn's observation kept), B05K (500-token tool budget), S1 (old observations replaced by summaries). 
ScienceWorld results and T3/W1 in Appendix Table~\ref{tab:ablation}; per-seed results are in Appendix Tables~\ref{tab:ablation_per_seed} and~\ref{tab:ablation_per_seed_sw}.}
\label{fig:ablation_seeds}
\end{figure*}

The ablation study comprises two parts: the component ablation (A/S10/M10/C10) and the masking-probability comparison (C05/C10/C20).

\paragraph{Masking alone (M10) is unreliable across environments.}
As shown in Figure~\ref{fig:ablation_seeds}, on WebShop M10 brings large gains under perturbation over the baseline A: the T1 success rate rises from 4.60\% to 38.40\%, with similar gains on B05K and S1---so in this environment, training with masking already delivers much of the degraded-context gain. On ScienceWorld (Appendix Table~\ref{tab:ablation}), however, M10 falls below A on six of eight conditions and exceeds A only on Clean and W1. Masking alone is therefore unreliable on its own, consistent with the concern raised in Section~\ref{sec:method_masking_filtering}.

\paragraph{Next-response filtering provides protection.}
Adding next-response filtering to masking (C10) reverses most of this: on ScienceWorld, C10 is again above A on six of eight conditions and well above M10 where masking alone collapses. On WebShop, C10 further exceeds M10 on the degraded conditions (paired 95\% CIs all but T3 excluding zero, Appendix Table~\ref{tab:weekend_paired}) and reverses the harm that masking alone inflicts on Clean: M10 drops to 45.60\% (below A's 47.40\%), while C10 is back at 48.80\%. Mechanistically, the filtered responses are exactly those most sensitive to masking: under masked rescoring their log-probability drops by 0.17--0.34 nat/token, versus 0.011--0.035 for other exposed targets (Appendix~\ref{sec:logprob_proxy}).

\paragraph{Masking still supplies the learning signal in C10.}
S10 (filtering only) isolates the role of masking. On WebShop, C10 exceeds S10 on T1, B05K, and S1 by 27.60, 23.13, and 24.14 points, a gain attributable to masking; on ScienceWorld, C10 exceeds S10 on four conditions (T1, T3, B05K, and S1). Masking therefore adds to filtering on most history-omission and compression conditions, but not under E30A on ScienceWorld, where S10 alone is stronger.

\paragraph{The default masking probability is optimal under all degraded conditions.}
\label{sec:mask_sensitivity}
On WebShop seed 2, $p=0.1$ outperforms both $p=0.05$ and $p=0.2$ under all seven degraded conditions (Appendix Figure~\ref{fig:mask_sensitivity}). Robustness is non-monotonic in $p$: increasing $p$ adds degraded-context training but also removes more training targets and increases the context shift. Appendix Table~\ref{tab:p_sensitivity} and Section~\ref{sec:exposure_analysis} give the full results and explain why $p=0.1$ suffices.

We therefore use C10 ($p=0.1$) as VeilGRPO in all subsequent experiments.

\subsection{Main results}
\label{sec:main_results}

\paragraph{Full observation performance is generally better.}
Under full observation, C10's success rate exceeds A's by 2.60, 2.33, and 0.22 points on WebShop, ScienceWorld, and DeepSearch-MH, respectively, all point estimates positive. The improvement is more pronounced on the 9B model, where the full-observation success rate rises from 45.20\% to 52.40\%, with an interval of $[3.6,10.8]$ points that excludes zero. The only exception is ALFWorld: the baseline already reaches the ceiling, and C10 completes 4 fewer tasks (few discordant pairs make the interval unstable).

\paragraph{Substantial improvement under missing historical observations.}
Under WebShop T1, the success rate rises from 2.20\% to 44.40\%, with a difference interval of $[38.00,46.60]$ points. The gain persists when older responses are also deleted: ALFWorld W1 rises from 16.42\% to 63.43\%, with an interval of $[38.06,55.97]$ points. On the larger 9B model, T1 rises from 0.00\% to 44.80\%, and all eight conditions in the table improve. The paired intervals by condition are in Appendix~\ref{sec:paired_all}.

\paragraph{Gains transfer to perturbation forms unseen during training.}
Training applies only placeholder masking to historical observations; this section tests whether the gains transfer to perturbation forms that qualitatively differ. B05K raises WebShop from 8.40\% to 45.00\% and ScienceWorld by 5.33 points. S1, whose summaries contain no placeholder, still rises from 13.20\% to 44.40\% and ScienceWorld by 5.67 points. E30A moves the perturbation from the history to the current turn; DeepSearch-MH rises from 34.44\% to 37.22\% (95\% CI $[0.11,5.44]$) and ScienceWorld by 6.67 points. Pnoise and Ptrunc go further still, corrupting the incoming feedback rather than hiding or replacing it; ScienceWorld improves under both. Under the remaining conditions where the difference is not significant, this is mostly because the baseline itself is barely affected and there is little headroom (Section~\ref{sec:score_mechanism}); the one adverse case is a significant drop on ALFWorld under truncation ($-5.22$). Per-condition intervals are in Appendix~\ref{sec:extended_results}.

\paragraph{Comparison with a context-omission training baseline.}
A natural contrast to VeilGRPO is Agent-Omit \citep{ning2026agentomit}, a method also trained to act with degraded history--omitting earlier tool observations at rollout time to save tokens. We retrain its observation-omission variant on Qwen3.5-4B (SFT, then RL) and evaluate it under the same protocol (Table~\ref{tab:agent_omit_webshop}; Appendix~\ref{sec:agent_omit_details}). Its cold-start stage performs on par with the untrained base; after RL, Clean rises but remains below A; the policy is, however, far less affected by history loss. VeilGRPO exceeds Agent-Omit under all eight conditions, by 2.8 to 20.2 points; the paired 95\% CIs (Appendix Table~\ref{tab:agent_omit_paired}) exclude zero under seven conditions (e.g., $+18.4$ points on Clean, $[14.0, 22.8]$), the exception being W1. Agent-Omit does reduce the tokens the model processes per episode at inference; VeilGRPO does not target that axis.

\begin{table}[t]
\centering
\footnotesize
\setlength{\tabcolsep}{2pt}
\resizebox{\columnwidth}{!}{%
\begin{tabular}{lrrrrrrrr}
\toprule
Method  & Clean & E70H & T1 & T3 & W1 & B05K & S1 & E30A  \\
\midrule
Base  & 23.80 & 24.40 & 20.40 & 22.00 & 20.20 & 19.40 & 18.80 & 23.60  \\
AO (SFT) & 24.80 & 23.40 & 24.20 & 24.80 & 16.00 & 24.00 & 23.60 & 25.80  \\
AO (SFT+RL) & 31.40 & 32.60 & 31.60 & 31.80 & 15.40 & 32.20 & 24.20 & 28.40  \\
A  & 47.20 & 41.60 & 2.20 & 33.20 & 0.00 & 8.40 & 13.20 & 43.80  \\
C10  & 49.80 & 48.00 & 44.40 & 50.40 & 18.20 & 45.00 & 44.40 & 46.80  \\
\bottomrule
\end{tabular}%
}
\caption{The context-omission baseline Agent-Omit \citep{ning2026agentomit} (AO) for WebShop 4B, against Base, A, and C10; SFT is its cold start alone and SFT+RL the full method. Agent-Omit is evaluated with the same 20-turn limit (Appendix~\ref{sec:agent_omit_details}). Condition codes follow Table~\ref{tab:perturbation_protocol}.}
\label{tab:agent_omit_webshop}
\end{table}

\paragraph{Computational cost.}
\label{sec:cost}
VeilGRPO generates no additional trajectories for augmentation and requires no extra reward model or dependency identification model. On WebShop, C10's cumulative environment action count is lower than A's (65.2k vs.\ 93.7k), and the total training time is also lower (85.0 vs.\ 107.0 minutes). Timing conventions and per-run statistics are in Appendix Table~\ref{tab:webshop_cost}. At training time, Agent-Omit additionally requires cold-start data synthesis, SFT, and continuation rollouts.

\section{Analysis}
\label{sec:analysis}

We measure how much of a full-observation update transfers to a degraded context (Section~\ref{sec:score_mechanism}), show what the degraded-view update adds to it (Section~\ref{sec:method_analysis}), and trace how the gain manifests online (Section~\ref{sec:behavior_analysis}).

\subsection{The coverage gap of full-observation training}
\label{sec:score_mechanism}
Let $\psi_F(y,c)=\nabla_\theta\log\pi_\theta(y\mid c)$ and $\psi_M(y,\tilde c)=\nabla_\theta\log\pi_\theta(y\mid\tilde c)$. With no masking ($\tilde c=c$), Eq.~\eqref{eq:veil_objective} reduces to the full-observation GRPO objective; with clipping inactive, its gradient is
\begin{equation*}
 g_F=\sum_{u\in\mathcal I}\frac{A_u\,\psi_F(y_u,c_u)}{B\max(I_i,1)},
\end{equation*}
where $I_i$ is the number of targets in trajectory $i$ and $\mathcal I$ all training targets. After one step $\theta'=\theta+\eta g_F$, the log-probability change of the same target under a degraded condition is

\begin{equation}
\begin{aligned}
 &\log\pi_{\theta'}(y\mid\tilde c)-\log\pi_\theta(y\mid\tilde c)\\
 &\qquad=\eta\,\psi_M(y,\tilde c)^\top g_F+O(\eta^2).
\end{aligned}
\label{eq:cross_view_transfer}
\end{equation}

The first-order effect of full-observation training on a degraded condition is therefore set by the cross-view inner product, which GRPO's ratio and clipping---active only within the same context---do not control; Appendix~\ref{sec:score_details} gives a shared-parameter counterexample where it is negative. Behavior learned under full observation is thus not guaranteed to persist in a degraded context. 

\paragraph{The learning directions of the two views diverge substantially.}
On the WebShop baseline A, we compute $g_F^{\mathcal K}$ and $g_M^{\mathcal K}$ on saved rollouts holding retained targets and advantage weights fixed so that only the conditioning context differs (protocol in Appendix~\ref{sec:gradient_cosine}). Only exposed tokens---retained tokens whose prefix contains a masked observation---differ between the two views; the rest cancel.

Empirically, exposed tokens account for 6.5\%--60.5\% of all nonzero-advantage retained tokens, yet drive a relative gradient change $\lVert g_M^{\mathcal K}-g_F^{\mathcal K}\rVert/\lVert g_F^{\mathcal K}\rVert$ of 0.43--1.58. Restricting to exposed tokens, the gradient cosine between the two views is only 0.17--0.28 across the six settings (Appendix Table~\ref{tab:gradient_cosine}), an angle of about $74^\circ$--$80^\circ$. A same-view control gives a cosine of at least 0.9998, so the deviation is not numerical noise.

For responses under missing history, full-observation training provides only weak first-order transfer; this is precisely what the context term $\Delta g_{\mathrm{ctx}}$ in Section~\ref{sec:method_analysis} supplements.

\paragraph{Weak transfer manifests as failure on jointly successful tasks.}
On WebShop, on the tasks that both A and C10 successfully solve under full observation, A solves only 5.98\% of them under T1, whereas C10 solves 85.87\% (Appendix~\ref{sec:common_clean_appendix}); the gap under degradation therefore does not come from a difference in full-observation ability.

\paragraph{C10 is substantially more robust where the gap is large.}
Appendix Figure~\ref{fig:robustness_drop_seed2} compares each method's drop relative to
its \emph{own} full-observation performance, which removes differences
in full-observation ability. C10's drop is smaller in 89 of the 105
conditions; the remaining 16 are conditions where A itself drops under
5 points (C10's drop exceeds A's by at most 5.4). The gains track the
size of the gap: in all 40 conditions where A drops by at least 10
points, C10's drop is smaller (mean drop 23.1 vs.\ 9.2), most visibly on ALFWorld W1, where A drops 83.6 points and C10 only
33.6.

\subsection{Decomposing the degraded-view update}
\label{sec:method_analysis}

VeilGRPO updates directly in the degraded context: at $\theta_0=\theta_{\mathrm{old}}$, the gradient of Eq.~\eqref{eq:veil_objective} is
\begin{equation*}
 g_M=\sum_{u\in\mathcal K}\frac{A_u\,\psi_M(y_u,\tilde c_u)}{B\max(K_i,1)}.
\end{equation*}
We first ask what update $g_M$ performs on the policy (Eq.~\eqref{eq:masked_distillation_covariance}), then how it differs from $g_F$ (Eq.~\eqref{eq:gradient_decomposition}).

\paragraph{Signed distillation and task signal.}
To see what $g_M$ does to the policy, fix a full prefix $c$ and its masked view $\tilde c$. At this prefix the sampled token $y$ follows the frozen full-view policy $q$; let $w(y)$ be the mean of the coefficient $A_u/[B\max(K_i,1)]$ in $g_M$ given $y$, and $\bar w=\mathbb E_q[w]$. The prefix's contribution to $g_M$ is then $\mathbb E_q[w\psi_M]$ with $p_M=\pi_\theta(\cdot\mid\tilde c)$; splitting $w=\bar w+(w-\bar w)$ gives

\begin{equation}
\begin{aligned}
 \mathbb E_q[w\psi_M]
 ={}&-\bar w\,\nabla_\theta D_{\mathrm{KL}}(q\Vert p_M)\\
 &+\mathbb E_q\bigl[(w-\bar w)\psi_M\bigr].
\end{aligned}
\label{eq:masked_distillation_covariance}
\end{equation}

The first term is distillation toward the sampled tokens $q$ with coefficient $\bar w$, the expected task outcome at this prefix: a positive outcome pulls the masked-view policy toward the full-view behavior, while a negative one pushes it away. The second term is the credit assignment within the prefix among the sampled tokens (above $\bar w$ up, below down), not distillation. VeilGRPO thus reuses full-view behavior weighted by task outcome with a signed coefficient, rather than imposing a fixed-positive-coefficient consistency constraint on all prefixes. The derivation and logit form are in Appendices~\ref{sec:conditional_distillation} and~\ref{sec:logit_form}.

\paragraph{Three-term decomposition relative to A.}
To compare $g_M$ with $g_F$ term by term, let $v_u=\psi_F(y_u,c_u)$ be the full-context score and $\delta v_u=\nabla_\theta\bigl[\log\pi_\theta(y_u\mid\tilde c_u)-\log\pi_\theta(y_u\mid c_u)\bigr]_{\theta_0}$ the score difference between the masked and full contexts, so that $\psi_M(y_u,\tilde c_u)=v_u+\delta v_u$. Let $\lambda_u^0=1/[B\max(I_i,1)]$ and $\lambda_u^M=1/[B\max(K_i,1)]$ denote the within-trajectory normalization coefficients before and after filtering, and let $\mathcal D=\mathcal I\setminus\mathcal K$ be the set of filtered-out targets. With data and parameters fixed, splitting $\mathcal I$ into $\mathcal K$ and $\mathcal D$ gives
\begin{equation}
 g_M-g_F
 =\Delta g_{\mathrm{del}}+\Delta g_{\mathrm{norm}}+\Delta g_{\mathrm{ctx}},
\label{eq:gradient_decomposition}
\end{equation}
\begin{equation*}
\begin{aligned}
 \Delta g_{\mathrm{del}}&=-\textstyle\sum_{u\in\mathcal D}\lambda_u^0A_uv_u,\\
 \Delta g_{\mathrm{norm}}&=\sum_{u\in\mathcal K}(\lambda_u^M-\lambda_u^0)A_uv_u,\\
 \Delta g_{\mathrm{ctx}}&=\sum_{u\in\mathcal K}\lambda_u^MA_u\,\delta v_u.
\end{aligned}
\end{equation*}
The three terms are the removal of the filtered-out targets' contribution ($\Delta g_{\mathrm{del}}$), the rescaling of the retained weights as the per-trajectory denominator changes from $I_i$ to $K_i$ ($\Delta g_{\mathrm{norm}}$), and the effect of re-scoring the retained targets under the masked context ($\Delta g_{\mathrm{ctx}}$). The derivation is in Appendix~\ref{sec:derivation}. In Section~\ref{sec:analysis_ablation}, S10 introduces the first two terms, M10 the third, and C10 all three.

\subsection{Recovery rather than repetition}
\label{sec:behavior_analysis}

When information goes missing, A tends to repeat its previous action, whereas C10 recovers, by advancing the task or by re-retrieval. On WebShop T1, 94.00\% of A's episodes exhaust the turn limit and 61.00\% contain adjacent repeated calls, versus 12.60\% and 14.60\% for C10; even on the equal-length prefixes of the 211 instances in which only C10 succeeds, A's repetition rate is 25.76\% versus C10's 1.14\% (Appendix Table~\ref{tab:paired_behavior_seeds}). The second form is visible on DeepSearch-MH under E30A: C10 re-retrieves immediately after missing feedback more often than A (90.91\% vs.\ 80.34\% of episodes), and only 4\% of its retrievals repeat the previous query---it varies the query to recover the missing information rather than looping. These behavior statistics are post hoc associations with success, not causal attributions.

\section{Conclusion}
\label{sec:conclusion}

Full-observation GRPO leaves a coverage gap under degraded contexts.
VeilGRPO narrows it without extra environment interaction or auxiliary
models, masking tool observations and filtering the following responses
only at the update stage. Across four environments and 105 perturbation
conditions, it improves full-observation performance in most settings,
is most robust where the baseline degrades most, and transfers to
perturbations unseen in training. Its degraded-view update acts as
signed distillation weighted by task outcome rather than a fixed
consistency penalty. Because only the conditioning and loss mask
change, it should port to other policy-gradient methods, with
dependency-aware filtering as the next step.

\label{sec:main_end}

\section*{Limitations}

VeilGRPO is positioned as a training-time augmentation: it reuses trajectories sampled under full observation and applies masking and filtering only at the update stage, rather than collecting degraded online trajectories. This design leaves a discrepancy between the training sequences and the true online history (especially when newly-arrived feedback is invisible), and gradient analysis on fixed trajectories cannot replace online interaction evaluation. Our online evaluation confirms the robustness gains; future work can extend to more realistic tool failures (e.g., those that simultaneously alter content, timing, and environment state).

Next-response filtering is a local heuristic that approximates evidence dependency by immediate adjacency. It may miss cross-turn dependencies, so that subsequent responses lacking sufficient basis are still trained, and may also mistakenly remove useful signals from responses that do not depend on the masked observation. The current implementation is a trade-off between simplicity and completeness; dependency-aware filtering warrants future exploration.

Our gradient decomposition targets the core surrogate objective on fixed data and is an identity-based diagnostic; it does not constitute a guarantee of task-return improvement or optimization convergence. The conclusions are limited to the evaluated GRPO configurations, models, environments, and observation perturbations.

We compare against one interaction-time omission method (Agent-Omit) on WebShop only; other interaction-time masking training and explicit cross-view consistency regularization remain uncompared, the latter because it corresponds to a different training objective. Except for the A, S10, M10, and C10 runs on WebShop and ScienceWorld, which use three training seeds, all reported results are single-seed and do not support conclusions about cross-training-seed stability.


\bibliography{custom}
\appendix

\section{Training and Implementation Details}
\label{sec:impl}

\subsection{Data Splits and Training Configuration}
\label{sec:data_splits}

WebShop data are split by task ID: the test set is 0--499, development candidates are 500--1499, and training candidates start from 1500. The experiments use 1,600 and 200 tasks from the training and development candidates, respectively, and the full 500 test tasks. ALFWorld uses the official \texttt{train}, \texttt{valid\_seen}, and \texttt{valid\_unseen} splits, taking 1,600, 140, and 134 tasks, respectively; the latter two serve as the development set and for result reporting. ScienceWorld uses its native task-variant splits \texttt{train/dev/test}, taking 1,600, 150, and 300 tasks, respectively, under the \texttt{easy} simplified setting.

We checked the actual JSONL files of the three environments item by item: task IDs are unique within each set, and the training, development, and evaluation sets have empty task-ID intersections; the file SHA-256 hashes match the corresponding training run manifests. Data splits are separated from the training random seeds: each group of training seeds uses a fixed data set, run parameters record the sampling seed and data-shuffling options, and DeepSearch uses a pre-constructed scheduling file.

The 4B main-table training is initialized from the same Qwen3.5-4B base model; the 9B comparison is initialized from Qwen3.5-9B. All configurations use Adam with a constant learning rate of $10^{-6}$, 16 tasks per batch with 8 trajectories per task (global batch size 128), and 100 updates. The training generation temperature is 1.0, with a single-response limit of 1,024 tokens; the final iter99 checkpoint is used for result reporting. Both training and evaluation use a 32,768-token context budget. At evaluation, the generation temperature is 0, the single-output limit is 1,024 tokens, and the interaction-turn limits are WebShop 20, ALFWorld 50, ScienceWorld 100, and DeepSearch 8; ScienceWorld is additionally constrained by the task's own step limit. Rewards and success conditions are in Appendix~\ref{sec:success_rules}.

\begin{table}[t]
\centering
\small
\begin{tabular}{lrrr}
\toprule
Environment & Training & Development & Evaluation \\
\midrule
WebShop & 1,600 & 200 & 500 \\
ALFWorld & 1,600 & 140 & 134 \\
ScienceWorld & 1,600 & 150 & 300 \\
DeepSearch-MH & 1,600 & 210 & 900 \\
\bottomrule
\end{tabular}
\caption{Task set sizes used in the experiments. DeepSearch's training and development sets are the original mixed QA data; the evaluation here is restricted to the 900 multi-hop questions, so its training set should not be interpreted as containing only multi-hop questions.}
\label{tab:data_splits}
\end{table}

\paragraph{DeepSearch-MH data splits.}
The evaluation set contains 300 questions each from HotpotQA, 2WikiMultihopQA, and MuSiQue. There are no duplicate questions within the 900-question set or between it and the 1,600 training questions, the 210 development questions, or the earlier 700 evaluation questions. This set is used for multi-hop QA evaluation; training still follows the original data and question schedule.

\subsection{Inference and Training Execution Configuration}
\label{sec:execution_config}
The trained models are Qwen3.5-4B and the supplementary Qwen3.5-9B, both using the \texttt{no\_buffer} linear-attention cache strategy. The probability correction omitted by the core surrogate objective is applied per run according to the actual switches, after which the configured optimizer performs the parameter update; per-run configurations are in the execution records of the reproduction materials.
The launch manifests of the A/C10, S10/M10, C05/C20, and 9B runs record the same software stack: PyTorch \texttt{2.11.0+cu129}, Transformers \texttt{5.12.1}, SGLang \texttt{0.5.15.post1}, and Megatron Core \texttt{0.19.2+4b4acac9a}. These versions come from the records at training launch and are not used to infer the version of any historical independent evaluation service.

The environment manifest records WebShop commit \texttt{64fa2a5c15c7}, ALFWorld \texttt{0.4.2} with TextWorld \texttt{1.7.0}, and ScienceWorld \texttt{1.2.3}. DeepSearch's single-answer submission protocol uses terminal confirmation, with the retriever \texttt{e5-base-v2} returning 3 results per query; environment and data hashes are provided with the manifest. All runs use a 4+4 GPU configuration: 4 H100 80GB for training and 4 H100 80GB for rollout. The S10/M10 and C05/C20 4B runs use a static memory ratio of 0.8, consistent with the corresponding A/C10 configuration; the two 9B groups use TP4 with optimizer CPU offload and logprob recompute. The component and masking-probability comparisons use an evaluation concurrency of 64, and some main results use 128.

\subsection{Probability Correction and Rescoring}
\label{sec:probability_correction}

\paragraph{Correction form.}
The actual implementation can apply a token-level Truncated Importance Sampling (TIS) correction.
Let $\ell_u^{\mathrm{train}}$ be the log-probability computed by the training-side old policy for token $u$,
$\ell_u^{\mathrm{sample}}$ the corresponding log-probability provided by the sampling side,
and the correction weight be
\begin{equation}
    \omega_u=
    \operatorname{clip}\!\left(
        \exp\!\left(
            \ell_u^{\mathrm{train}}
            -\ell_u^{\mathrm{sample}}
        \right),
        0,2
    \right).
    \label{eq:implementation_correction}
\end{equation}
When enabled, this weight multiplies the policy loss of the corresponding token,
without changing the loss mask or the normalization denominator of retained tokens;
when disabled, it is equivalent to $\omega_u=1$.
The core surrogate objective in the main text omits this implementation-layer weight.

\paragraph{Settings per configuration.}
WebShop 4B's A, S10, M10, and C10 all disable
\texttt{--use-tis};
WebShop 9B's A/C10 and 4B's C05/C20 also disable it.
ScienceWorld's A, S10, M10, and C10 all enable the correction,
using the same default clip range $[0,2]$.
The A/C10 in the ALFWorld and DeepSearch main tables also enable it.
Thus, within each environment the reported comparisons share the same correction switch and threshold,
while settings differ across environments.

\paragraph{Probability source and rescoring.}
The training side uses the old-policy probability computed by Megatron in the training view;
when the single-step update condition is met, the stop-gradient copy of the current forward probability can be reused.
The sampling-side probability usually comes from SGLang's generation records.
In the audited ScienceWorld and DeepSearch C10 launch records,
training-view rescoring is enabled and the sampling-side probability field is replaced by
the probability computed by SGLang under the masked view;
A keeps the generation probability of the full view.
For WebShop seed-2 C10, the training-view rescoring switch is off,
and the above importance correction is not enabled.
A consistent correction switch does not mean that the conditioning input or probability-computation path is identical across groups (some runs did not save the rescoring environment variable). Because sampling and training parameters may have synchronization lag, this correction involves execution-backend and parameter differences and is not a complete importance-sampling correction for the distribution of degraded online trajectories; the main-text theory targets the core surrogate objective that omits this weight.

\subsection{Training Cost Statistics}
\label{sec:cost_appendix}
\begin{table}[t]
\centering
\small
\setlength{\tabcolsep}{5pt}
\resizebox{\columnwidth}{!}{%
\begin{tabular}{lrrrrr}
\toprule
Config & Actions & Targets/M & Generation & Training & Total time \\
\midrule
A (three-seed mean) & 87,817 & 3.70 & 53.73 & 23.51 & 103.02 \\
C10 (three-seed mean) & 72,713 & 4.45 & 53.71 & 20.19 & 99.35 \\
\midrule
A (seed 2) & 93,704 & 3.37 & 55.69 & 24.30 & 107.02 \\
C10 (seed 2) & 65,206 & 2.24 & 43.25 & 17.52 & 85.02 \\
\bottomrule
\end{tabular}%
}
\caption{Training cost of A and C10 on WebShop: run means over three training seeds, and the single seed-2 run reported in the main text. Each run consists of 100 updates and 12,800 trajectories; M denotes million tokens, and time is in minutes. A is full-observation GRPO, and C10 is 10\% training observation masking with next-response filtering.}
\label{tab:webshop_cost}
\end{table}

Table~\ref{tab:webshop_cost} uses existing training logs. The action count is the cumulative number of environment action steps in the logs; the target count is the number of generated tokens retained by the loss mask, including zero-advantage trajectories, and is neither the input length nor FLOPs. The generation and training-side times accumulate the framework's \texttt{rollout\_time} and \texttt{actor\_train\_time} timers, respectively. The total time spans the launch-to-exit interval of a successful training process, including startup, synchronization, saving, and in-training development-set evaluation, but excluding the subsequent independent test evaluation. Across the three seeds, C10's total-time differences relative to A are $+11$, $-22$, and $0$ minutes, so a consistent training speedup cannot be claimed. Different policies also produce different response lengths and interaction volumes: even though C10 deletes some targets on a fixed trajectory, its cumulative retained-target count can still exceed A's.

\subsection{Agent-Omit Baseline Protocol and Results}
\label{sec:agent_omit_details}
Agent-Omit \citep{ning2026agentomit} trains the policy to drop earlier tool observations at rollout time by emitting an omission tag before a tool call, in two stages: a cold-start SFT on synthesized omission trajectories, then GRPO with an omission reward and partial-trajectory continuations. We retrain it from Qwen3.5-4B on the WebShop training set. SFT uses 2,174 synthesized items from 280 trajectories (5 epochs, learning rate $10^{-6}$). RL starts from the SFT checkpoint with the same batch size and learning rate as A and C10 (16 tasks $\times$ 8 trajectories, $10^{-6}$) and keeps Agent-Omit's own KL penalty (coefficient $10^{-3}$, low-variance estimator); the importance correction of Appendix~\ref{sec:probability_correction} is also enabled because its sampled and trained contexts differ, whereas WebShop A and C10 use neither. We reproduce observation omission only, as the harness has no thinking blocks, and the omission prompt uses the harness's tool-call format. Evaluation follows Table~\ref{tab:main_results} (same test set, greedy decoding, perturbations) in composed mode, where the policy's own omissions and the perturbation both apply. These evaluations used a 20-turn limit, the same as for VeilGRPO. Under Clean, the RL-stage policy omits 5.2 observations per episode on average and processes about 31\% fewer tokens per episode than the same trajectories rendered without omission (median). The original paper reports any-positive accuracy with different training data, a different base model, a 12-turn limit, and a differently configured WebShop environment, so its numbers are not comparable to ours.

Table~\ref{tab:agent_omit_paired} gives the paired intervals behind the comparison in Section~\ref{sec:main_results}.

\begin{table*}[t]
\centering
\small
\setlength{\tabcolsep}{5pt}
\begin{tabular}{lcccc}
\toprule
Condition & AO(RL)$-$A & C10$-$AO(RL) & AO(SFT)$-$Base & AO(RL)$-$AO(SFT) \\
\midrule
Clean & $\mathbf{-15.8}$ [$-20.4$, $-11.0$] & $\mathbf{+18.4}$ [$+14.0$, $+22.8$] & $+1.0$ [$-2.6$, $+4.4$] & $\mathbf{+6.6}$ [$+2.0$, $+11.2$] \\
E70H & $\mathbf{-9.0}$ [$-14.0$, $-4.0$] & $\mathbf{+15.4}$ [$+11.0$, $+19.8$] & $-1.0$ [$-4.2$, $+2.2$] & $\mathbf{+9.2}$ [$+4.8$, $+13.6$] \\
T1 & $\mathbf{+29.4}$ [$+25.2$, $+33.6$] & $\mathbf{+12.8}$ [$+8.4$, $+17.2$] & $\mathbf{+3.8}$ [$+0.6$, $+7.0$] & $\mathbf{+7.4}$ [$+3.0$, $+11.8$] \\
T3 & $-1.4$ [$-6.6$, $+4.0$] & $\mathbf{+18.6}$ [$+14.2$, $+23.0$] & $+2.8$ [$-0.6$, $+6.2$] & $\mathbf{+7.0}$ [$+2.6$, $+11.6$] \\
W1 & $\mathbf{+15.4}$ [$+12.4$, $+18.6$] & $+2.8$ [$-0.4$, $+6.2$] & $\mathbf{-4.2}$ [$-7.2$, $-1.2$] & $-0.6$ [$-4.2$, $+3.0$] \\
B05K & $\mathbf{+23.8}$ [$+19.6$, $+28.2$] & $\mathbf{+12.8}$ [$+8.4$, $+17.2$] & $\mathbf{+4.6}$ [$+1.2$, $+8.0$] & $\mathbf{+8.2}$ [$+3.8$, $+12.6$] \\
S1 & $\mathbf{+11.0}$ [$+7.4$, $+14.8$] & $\mathbf{+20.2}$ [$+15.8$, $+24.6$] & $\mathbf{+4.8}$ [$+1.6$, $+8.0$] & $+0.6$ [$-3.8$, $+5.0$] \\
E30A & $\mathbf{-15.4}$ [$-20.0$, $-10.8$] & $\mathbf{+18.4}$ [$+14.0$, $+22.8$] & $+2.2$ [$-1.2$, $+5.6$] & $+2.6$ [$-1.6$, $+7.0$] \\
\bottomrule
\end{tabular}
\caption{Paired success-rate differences (percentage points) involving Agent-Omit on WebShop (seed 2, 500 tasks, 20 turns), with task-level bootstrap pointwise 95\% intervals (20,000 resamples); bold marks intervals excluding zero. AO(RL) is the full method and AO(SFT) its cold-start stage.}
\label{tab:agent_omit_paired}
\end{table*}

\section{Evaluation Protocol and Statistical Methods}
\label{sec:eval_protocol}

\subsection{Observation Perturbation Protocol}
\label{sec:perturbation_protocol}

Table~\ref{tab:perturbation_protocol} defines all perturbation codes used in the result tables; letter case indicates the same condition.
Except for the W series, observation transformations preserve the responses already generated by the model; all conditions preserve the opening consisting of the system instruction, task, and initial observation.
Observation transformations apply to the tool feedback used for subsequent decisions and do not change the reward-determination rule.

\paragraph{Turns, sampling, and persistence.}
One model response counts as one turn, including responses that produce no valid tool call.
Before generating the $t$-th turn's response, let the age of the tool observation in the $i$-th turn's input be $a=t-i$; a newly-arrived observation has age zero.
T$k$ retains tool observations with $a<k$, not merely counting the last $k$ successful tool calls.
The E series assigns each observation a fixed uniform number $u_i$ determined by the perturbation seed, task identifier, and observation position.
E70H retains observations with $a=0$ and masks those with $a\ge1$ when $u_i<0.7$;
no re-sampling occurs each turn, and a masked observation is never restored later.
Other E$h$H conditions only change the threshold $h/100$; E30A uses the threshold $0.3$ starting from $a=0$.
The default perturbation seed is 0, and E30AS1/E30HS1 use 1; these suffixes do not denote an extra training seed.
Fixed sampling makes the choice at the same position of the same task reproducible.

\begin{table*}[t]
\centering
\small
\begin{tabular}{p{0.16\textwidth}p{0.20\textwidth}p{0.53\textwidth}}
\toprule
Code & Operation and parameters & Visible content and retention rule \\
\midrule
Clean & No extra perturbation & Uses the full interaction history, still subject to the unified interaction and context limits. \\
E10H/E30H/ E50H/E70H & History observation masking; $p=0.1/0.3/0.5/0.7$ & Observations are visible on arrival; from the next turn onward the text is persistently replaced by fixed sampling, with the message structure and model responses preserved. \\
E30A & Newly-arrived observation masking; $p=0.3$ & The selected observations are invisible from arrival and stay masked afterward; other messages and model responses are preserved. \\
E30AS1/E30HS1 & Corresponds to E30A/E30H; perturbation seed 1 & Only changes the fixed sampling, with the operation and parameters unchanged. \\
T1/T3/T5 & History tool-observation window; $k=1/3/5$ & Tool text with age $a\ge k$ is replaced by a placeholder; all model responses and the message structure are retained. \\
D/N/R suffixes of T1/T3/E70H & Replacement-text variants & The selection rule is unchanged. D keeps empty text, N uses a natural-language prompt, and R uses another placeholder; none deletes the whole tool message. \\
S1/S3 & Summary compression; $k=1/3$ & When $a\ge k$ and the tool message is at least 64 tokens long, a summary is generated once by the model under test and reused persistently; shorter messages remain intact. The prompt asks for at most 60 words, with a 200-token generation limit; the model's historical responses are retained. \\
W1/W3 & Full interaction-step window; $k=1/3$ & Only the latest $k$ ``model response and its following environment feedback'' pairs are retained; earlier responses and feedback are deleted together. \\
B025K/B05K/ B1K/B2K & Tool-message token budget; 250/500/1000/2000 & The serialized token counts of complete tool messages are accumulated from new to old, and old messages exceeding the budget are turned into placeholders. The current turn's tool observation is retained even if it exceeds the budget; the budget does not cover the opening or model responses, so it is not a hard total-context limit. \\
Pstale & Stale feedback; $p=0.3$ & Actions execute normally; when a different previous tool feedback exists, a hit replaces the new content with the previously shown tool feedback. \\
Ptrunc & Content truncation; $p=0.5$ & On hit, the first $\lfloor n/2\rfloor$ characters are kept and a truncation marker is appended; $n$ is the content's character count, and other messages are retained. \\
Pnoise & Character noise; letter-replacement probability 0.05 & ASCII letters in each tool feedback are independently sampled for replacement, with the random letter keeping the original case; non-ASCII characters and non-letters are unchanged. \\
Pfail & Action execution failure; $p=0.2$ & On hit the action is not executed, a temporary failure prompt is returned, and the environment state is unchanged; the model may continue or retry, and the turn still counts toward the interaction budget. \\
\bottomrule
\end{tabular}
\caption{Operations, parameters, and retention content of the reported evaluation conditions. The summary conditions S1/S3 differ in meaning from the training ablation S10.}
\label{tab:perturbation_protocol}
\end{table*}

The default masking text is \texttt{[content omitted]}.
The N suffix uses \texttt{(This earlier page is no longer available.)}, and the R suffix uses \texttt{[page removed]}.
Summaries start with \texttt{[Summary of an earlier page]}, are generated from the task and the page to compress, and do not additionally provide the full history;
the 60-word limit is a prompt requirement, and 200 tokens is the generation limit.
The truncation marker is \texttt{[... output truncated]}.
Pfail returns a fixed prompt that the action is incomplete, the state is unchanged, and it can be retried.
The P series determines sampling by task identifier, turn, and perturbation seed; the generated degraded feedback is persistently retained as that turn's record.

\subsection{Full Task Success Criterion}
\label{sec:success_rules}

The evaluation program records the environment-returned episode reward for each trajectory and generates a boolean success flag with
\texttt{reward >= 1}; Table~\ref{tab:success_rules} gives the correspondence between each environment's reward and task completion.
In an evaluation run with $N$ tasks, the success rate is
\begin{equation}
 \mathrm{SR}=\frac{100}{N}\sum_{i=1}^{N}\mathbf{1}\{R_i\ge1\}.
\end{equation}
Trajectories that hit the interaction-turn, generation-length, or context limit without success count as failures;
partial reward, the purchase action itself, or the environment end flag itself does not equal success.
The main-text and appendix results include only runs with complete task counts and no infrastructure execution errors,
and the success rate is not computed by deleting failed tasks.
When multiple training seeds exist, the success rate of each run is computed first and then equally averaged over seeds.

\begin{table*}[t]
\centering
\small
\begin{tabular}{p{0.16\textwidth}p{0.32\textwidth}p{0.41\textwidth}}
\toprule
Environment & Success condition & Judgment and handling of partial completion \\
\midrule
WebShop & Official task reward reaches 1 & Uses the environment's native reward in $[0,1]$; tasks that only obtain partial matching reward after purchase do not count as success, and the purchase rate is not used as a substitute for the task success rate. \\
ALFWorld & Environment \texttt{won=true} & The worker returns reward 1 on task completion and 0 otherwise; hitting the step limit without completion counts as failure. \\
ScienceWorld & Environment task score reaches 100 & The worker's \texttt{won} is \texttt{score >= 100}, and the end reward is the non-negative score divided by 100; intermediate progress and partial scores below 100 do not count as success. \\
DeepSearch-MH & Submitted answer exactly matches any reference answer after normalization & Predictions and references are uniformly lowercased, ASCII punctuation removed, English articles a/an/the dropped, and consecutive whitespace merged, followed by exact whole-string comparison. A match returns 1, otherwise 0; no LLM judge or semantic similarity is used as a substitute for matching. \\
\bottomrule
\end{tabular}
\caption{Full task success judgment per environment, uniformly corresponding to the success flags in the evaluation records.}
\label{tab:success_rules}
\end{table*}

The current DeepSearch-MH runs use a single-submission protocol (\texttt{answers=single}):
after calling \texttt{answer} the task ends regardless of correctness, only a submission confirmation is returned, and no feedback for retry-after-error is provided to the policy.
Not submitting or submitting incorrectly both count as failure. Its answer normalization differs from the question-text normalization used for data deduplication:
the former is for exact answer matching, and the latter for checking duplicates between evaluation questions and training/development questions.

\subsection{Checkpoint Selection and Result Inclusion Rules}
\label{sec:inclusion_rules}
All results use the final iter99 checkpoint, and no checkpoint is selected for any perturbation or evaluation set. ALFWorld's in-training automatic evaluation uses \texttt{valid\_seen}; the 134 reported tasks come from \texttt{valid\_unseen}, used only for result reporting and observation (including records of intermediate checkpoints), not for method, hyperparameter, or checkpoint selection, and it is not a separately constructed independent test set. The main results use training seed 2 in all settings; the component ablation (A/S10/M10/C10) uses three training seeds on WebShop and ScienceWorld. DeepSearch-MH is the multi-hop evaluation set defined in this paper, and the three sources of its 900 questions are not counted as different training seeds.

Result inclusion depends only on completeness: an (environment, perturbation) combination is reported only if both compared sides complete all tasks with no infrastructure execution errors. All conditions satisfying this rule are listed in Appendix~\ref{sec:extended_results}, without filtering by the sign of the difference.

\subsection{Paired Statistical Method}
\label{sec:statistics_interpretation}
A and C10 are paired by the same task ID, and a task-level bootstrap with 20,000 resamples estimates the pointwise 95\% percentile interval of the success-rate difference. The interval characterizes task-sampling uncertainty under a fixed model and perturbation setting,
and does not estimate cross-training-seed population uncertainty.
Results of the same model under different perturbation conditions are correlated and cannot be regarded as independent replication evidence; no multiple-comparison correction is applied to any interval. In settings with few tasks such as ALFWorld, when discordant tasks are rare the percentile bootstrap interval is unstable and is not used alone to determine significance.
\section{Complete Experimental Results}
\label{sec:extended_results}

\subsection{All evaluation conditions per environment}
\begin{figure}[t]
\centering
\includegraphics[width=\columnwidth]{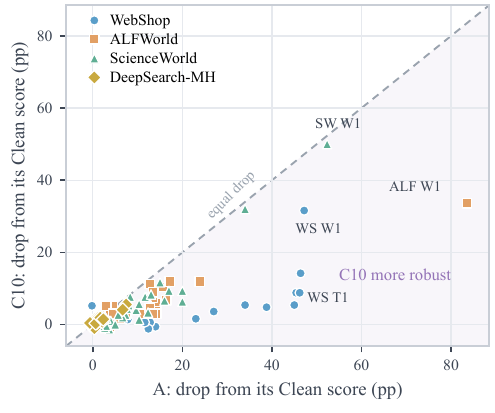}
\caption{The drop of A and C10, each relative to its own full-observation (Clean) performance (percentage points). Each point is one (environment, perturbation) condition, 105 non-Clean conditions in total; the shaded region below the dashed line indicates where C10's drop is smaller. A is full-observation GRPO, and C10 is 10\% observation masking with next-response filtering. Condition codes are defined in Table~\ref{tab:perturbation_protocol}.}
\label{fig:robustness_drop_seed2}
\end{figure}

Tables~\ref{tab:full_webshop}--\ref{tab:full_deepsearch} list, per environment, all perturbation evaluations of the included runs at the final checkpoint where both sides complete all tasks with no execution errors, reporting the full task success rate (\%) and the per-task paired difference of C10 relative to A; conditions are grouped by perturbation type, and the codes are defined in Table~\ref{tab:perturbation_protocol}. All rows use training seed 2. Figure~\ref{fig:robustness_drop_seed2} plots these 105 non-Clean conditions as the drop of A and C10 relative to each method's own Clean performance.
\begin{table}[tp]
\centering
\footnotesize
\setlength{\tabcolsep}{4.5pt}
\begin{tabular}{l rr r c}
\toprule
Condition & A & C10 & $\Delta$ & 95\% CI \\
\midrule
Clean & 47.20 & 49.80 & +2.60 & [-1.60,\,+6.80] \\
\addlinespace[2pt]
\multicolumn{5}{l}{\textit{History omission}} \\
E50H & 46.20 & 49.80 & +3.60 & [-1.00,\,+8.20] \\
E70H & 41.60 & 48.00 & \textbf{+6.40} & [+1.60,\,+11.20] \\
E70HD & 42.20 & 48.20 & \textbf{+6.00} & [+1.40,\,+10.60] \\
E70HN & 39.80 & 48.40 & \textbf{+8.60} & [+3.80,\,+13.40] \\
E70HR & 40.80 & 48.00 & \textbf{+7.20} & [+2.60,\,+12.00] \\
T1 & 2.20 & 44.40 & \textbf{+42.20} & [+38.00,\,+46.60] \\
T1D & 1.80 & 41.00 & \textbf{+39.20} & [+34.80,\,+43.60] \\
T1N & 0.80 & 35.60 & \textbf{+34.80} & [+30.60,\,+38.80] \\
T1R & 1.00 & 41.00 & \textbf{+40.00} & [+35.80,\,+44.20] \\
T3 & 33.20 & 50.40 & \textbf{+17.20} & [+12.40,\,+22.00] \\
T3D & 34.40 & 49.20 & \textbf{+14.80} & [+10.00,\,+19.60] \\
T3N & 34.80 & 51.00 & \textbf{+16.20} & [+11.40,\,+21.00] \\
T3R & 35.60 & 49.20 & \textbf{+13.60} & [+9.00,\,+18.40] \\
T5 & 45.80 & 49.80 & +4.00 & [-0.40,\,+8.40] \\
W1 & 0.00 & 18.20 & \textbf{+18.20} & [+14.80,\,+21.60] \\
W3 & 24.20 & 48.20 & \textbf{+24.00} & [+19.00,\,+29.00] \\
\addlinespace[2pt]
\multicolumn{5}{l}{\textit{Context compression}} \\
B05K & 8.40 & 45.00 & \textbf{+36.60} & [+32.20,\,+41.00] \\
B1K & 20.20 & 46.20 & \textbf{+26.00} & [+21.20,\,+30.80] \\
B2K & 39.40 & 48.40 & \textbf{+9.00} & [+4.40,\,+13.60] \\
S1 & 13.20 & 44.40 & \textbf{+31.20} & [+26.60,\,+35.80] \\
S3 & 43.40 & 50.60 & \textbf{+7.20} & [+2.80,\,+11.60] \\
\addlinespace[2pt]
\multicolumn{5}{l}{\textit{Feedback degradation}} \\
E30A & 43.80 & 46.80 & +3.00 & [-1.20,\,+7.20] \\
Pstale & 44.00 & 45.00 & +1.00 & [-3.20,\,+5.20] \\
Ptrunc & 44.80 & 48.60 & +3.80 & [-0.60,\,+8.20] \\
Pnoise & 44.40 & 47.00 & +2.60 & [-1.60,\,+6.80] \\
Pfail & 47.40 & 44.60 & -2.80 & [-7.20,\,+1.60] \\
\bottomrule
\end{tabular}
\caption{Task success rate (\%) and paired difference for all WebShop evaluation conditions, training seed 2, 500 tasks. $\Delta$ is C10$-$A (percentage points), and CI is the task-level paired bootstrap pointwise interval; bold marks intervals whose lower bound is above zero.}
\label{tab:full_webshop}
\end{table}
\begin{table}[tp]
\centering
\footnotesize
\setlength{\tabcolsep}{4.5pt}
\begin{tabular}{l rr r c}
\toprule
Condition & A & C10 & $\Delta$ & 95\% CI \\
\midrule
Clean & 100.00 & 97.01 & -2.99 & [-5.97,\,-0.75] \\
\addlinespace[2pt]
\multicolumn{5}{l}{\textit{History omission}} \\
E10H & 96.27 & 97.76 & +1.49 & [-1.49,\,+4.48] \\
E30H & 96.27 & 97.01 & +0.75 & [-2.24,\,+3.73] \\
E30HS1 & 97.76 & 96.27 & -1.49 & [-5.22,\,+2.24] \\
E50H & 97.01 & 95.52 & -1.49 & [-5.97,\,+2.24] \\
E70H & 94.78 & 94.03 & -0.75 & [-5.22,\,+3.73] \\
E70HD & 97.01 & 93.28 & -3.73 & [-7.46,\,+0.00] \\
E70HN & 92.54 & 94.03 & +1.49 & [-2.99,\,+5.97] \\
E70HR & 96.27 & 94.03 & -2.24 & [-5.97,\,+1.49] \\
T1 & 87.31 & 85.82 & -1.49 & [-7.46,\,+4.48] \\
T1D & 83.58 & 90.30 & +6.72 & [+0.00,\,+13.43] \\
T1N & 76.12 & 85.07 & \textbf{+8.96} & [+2.24,\,+15.67] \\
T1R & 84.33 & 86.57 & +2.24 & [-5.22,\,+9.70] \\
T3 & 85.82 & 91.04 & +5.22 & [-1.49,\,+11.94] \\
T3D & 85.82 & 93.28 & \textbf{+7.46} & [+1.49,\,+14.18] \\
T3N & 86.57 & 89.55 & +2.99 & [-3.73,\,+9.70] \\
T3R & 85.82 & 94.03 & \textbf{+8.21} & [+2.24,\,+14.93] \\
T5 & 88.81 & 94.03 & +5.22 & [+0.00,\,+11.19] \\
W1$^\dagger$ & 16.42 & 63.43 & \textbf{+47.01} & [+38.06,\,+55.97] \\
W3$^\dagger$ & 82.84 & 85.07 & +2.24 & [-4.48,\,+8.96] \\
\addlinespace[2pt]
\multicolumn{5}{l}{\textit{Context compression}} \\
B05K$^\dagger$ & 87.31 & 92.54 & +5.22 & [+0.00,\,+11.19] \\
B1K$^\dagger$ & 86.57 & 94.03 & \textbf{+7.46} & [+1.49,\,+13.43] \\
S1$^\dagger$ & 94.78 & 94.03 & -0.75 & [-3.73,\,+2.24] \\
S3$^\dagger$ & 95.52 & 93.28 & -2.24 & [-6.72,\,+2.24] \\
\addlinespace[2pt]
\multicolumn{5}{l}{\textit{Feedback degradation}} \\
E30A & 94.03 & 93.28 & -0.75 & [-5.97,\,+3.73] \\
E30AS1 & 95.52 & 91.79 & -3.73 & [-8.96,\,+1.49] \\
Pstale & 86.57 & 88.06 & +1.49 & [-5.22,\,+8.21] \\
Ptrunc & 97.01 & 91.79 & -5.22 & [-10.45,\,-0.75] \\
Pnoise & 94.03 & 95.52 & +1.49 & [-2.99,\,+5.97] \\
Pfail & 95.52 & 94.03 & -1.49 & [-5.97,\,+2.99] \\
\bottomrule
\end{tabular}
\caption{Task success rate (\%) and paired difference for all ALFWorld evaluation conditions, training seed 2, 134 tasks. $\Delta$ is C10$-$A (percentage points), and CI is the task-level paired bootstrap pointwise interval; bold marks intervals whose lower bound is above zero. The $^\dagger$ paired intervals come from the supplementary evaluation (Table~\ref{tab:paired_refresh}).}
\label{tab:full_alfworld}
\end{table}
\begin{table}[tp]
\centering
\footnotesize
\setlength{\tabcolsep}{4.5pt}
\begin{tabular}{l rr r c}
\toprule
Condition & A & C10 & $\Delta$ & 95\% CI \\
\midrule
Clean & 63.67 & 66.00 & +2.33 & [-2.33,\,+7.00] \\
\addlinespace[2pt]
\multicolumn{5}{l}{\textit{History omission}} \\
E10H & 60.00 & 67.33 & \textbf{+7.33} & [+2.67,\,+12.00] \\
E30H & 60.00 & 65.00 & \textbf{+5.00} & [+0.33,\,+9.67] \\
E30HS1 & 61.00 & 67.00 & \textbf{+6.00} & [+1.00,\,+11.00] \\
E50H & 59.67 & 65.00 & \textbf{+5.33} & [+0.33,\,+10.33] \\
E70H & 56.33 & 63.33 & \textbf{+7.00} & [+2.33,\,+12.00] \\
E70HD & 53.33 & 64.67 & \textbf{+11.33} & [+6.33,\,+16.33] \\
E70HN & 57.00 & 61.00 & +4.00 & [-0.67,\,+8.67] \\
E70HR & 54.00 & 62.00 & \textbf{+8.00} & [+2.67,\,+13.33] \\
T1 & 48.67 & 54.33 & \textbf{+5.67} & [+0.33,\,+11.00] \\
T1D & 47.67 & 59.33 & \textbf{+11.67} & [+6.67,\,+16.67] \\
T1N & 43.67 & 56.67 & \textbf{+13.00} & [+7.33,\,+18.67] \\
T1R & 46.67 & 56.67 & \textbf{+10.00} & [+4.67,\,+15.33] \\
T3 & 55.67 & 60.67 & +5.00 & [-0.33,\,+10.33] \\
T3D & 53.33 & 60.33 & \textbf{+7.00} & [+2.00,\,+12.00] \\
T3N & 51.33 & 62.67 & \textbf{+11.33} & [+6.33,\,+16.33] \\
T3R & 55.33 & 58.33 & +3.00 & [-2.33,\,+8.67] \\
T5 & 57.00 & 64.00 & \textbf{+7.00} & [+2.00,\,+12.00] \\
W1 & 11.33 & 16.00 & \textbf{+4.67} & [+2.00,\,+7.33] \\
W3 & 29.67 & 34.00 & \textbf{+4.33} & [+0.33,\,+8.33] \\
\addlinespace[2pt]
\multicolumn{5}{l}{\textit{Context compression}} \\
B025K & 56.00 & 61.67 & \textbf{+5.67} & [+0.67,\,+10.67] \\
B05K & 58.00 & 63.33 & \textbf{+5.33} & [+0.67,\,+10.00] \\
B1K & 60.67 & 64.33 & +3.67 & [-0.67,\,+8.00] \\
S1 & 60.67 & 66.33 & \textbf{+5.67} & [+0.67,\,+10.67] \\
S3 & 62.33 & 66.33 & +4.00 & [-0.67,\,+8.67] \\
\addlinespace[2pt]
\multicolumn{5}{l}{\textit{Feedback degradation}} \\
E30A & 51.67 & 58.33 & \textbf{+6.67} & [+1.33,\,+12.33] \\
E30AS1 & 52.00 & 58.33 & \textbf{+6.33} & [+1.33,\,+11.33] \\
Pstale & 43.67 & 59.67 & \textbf{+16.00} & [+10.67,\,+21.33] \\
Ptrunc & 50.67 & 57.67 & \textbf{+7.00} & [+2.00,\,+12.00] \\
Pnoise & 58.67 & 66.00 & \textbf{+7.33} & [+2.33,\,+12.33] \\
Pfail & 63.33 & 64.00 & +0.67 & [-4.33,\,+5.33] \\
\bottomrule
\end{tabular}
\caption{Task success rate (\%) and paired difference for all ScienceWorld evaluation conditions, training seed 2, 300 tasks. $\Delta$ is C10$-$A (percentage points), and CI is the task-level paired bootstrap pointwise interval; bold marks intervals whose lower bound is above zero.}
\label{tab:full_scienceworld}
\end{table}
\begin{table}[tp]
\centering
\footnotesize
\setlength{\tabcolsep}{4.5pt}
\begin{tabular}{l rr r c}
\toprule
Condition & A & C10 & $\Delta$ & 95\% CI \\
\midrule
Clean & 41.11 & 41.33 & +0.22 & [-2.22,\,+2.78] \\
\addlinespace[2pt]
\multicolumn{5}{l}{\textit{History omission}} \\
E30H & 41.67 & 41.67 & +0.00 & [-2.33,\,+2.33] \\
E50H & 41.44 & 41.56 & +0.11 & [-2.56,\,+2.78] \\
E70H & 40.22 & 41.56 & +1.33 & [-1.11,\,+3.78] \\
E70HD & 39.67 & 39.67 & +0.00 & [-2.44,\,+2.56] \\
T1 & 40.67 & 39.89 & -0.78 & [-3.33,\,+1.78] \\
T1D & 39.00 & 40.11 & +1.11 & [-1.44,\,+3.67] \\
T3 & 41.22 & 41.11 & -0.11 & [-2.56,\,+2.33] \\
T5 & 40.78 & 42.33 & +1.56 & [-1.11,\,+4.22] \\
W1 & 33.67 & 35.78 & +2.11 & [-0.33,\,+4.56] \\
W3 & 40.22 & 40.78 & +0.56 & [-2.00,\,+3.11] \\
\addlinespace[2pt]
\multicolumn{5}{l}{\textit{Context compression}} \\
B025K & 40.33 & 40.78 & +0.44 & [-2.11,\,+3.00] \\
B05K$^\dagger$ & 39.89 & 40.22 & +0.33 & [-2.33,\,+2.89] \\
B1K$^\dagger$ & 39.89 & 39.44 & -0.44 & [-2.89,\,+2.11] \\
S1 & 39.00 & 40.56 & +1.56 & [-0.89,\,+4.00] \\
S3$^\dagger$ & 41.78 & 40.89 & -0.89 & [-3.44,\,+1.56] \\
\addlinespace[2pt]
\multicolumn{5}{l}{\textit{Feedback degradation}} \\
E30A & 34.44 & 37.22 & \textbf{+2.78} & [+0.11,\,+5.44] \\
Pstale & 39.22 & 39.22 & +0.00 & [-2.44,\,+2.44] \\
Ptrunc & 40.44 & 41.00 & +0.56 & [-1.89,\,+3.00] \\
Pnoise & 39.44 & 39.44 & +0.00 & [-2.56,\,+2.67] \\
Pfail & 38.78 & 39.89 & +1.11 & [-1.33,\,+3.56] \\
\bottomrule
\end{tabular}
\caption{Task success rate (\%) and paired difference for all DeepSearch-MH evaluation conditions, training seed 2, 900 tasks. $\Delta$ is C10$-$A (percentage points), and CI is the task-level paired bootstrap pointwise interval; bold marks intervals whose lower bound is above zero. The $^\dagger$ paired intervals come from the supplementary evaluation (Table~\ref{tab:paired_refresh}).}
\label{tab:full_deepsearch}
\end{table}

\subsection{Per-seed results of the WebShop main table}
\label{sec:webshop_seed_detail}
The main table reports training seed 2. The table below lists the success rate and sample standard deviation (\%) of the three training seeds as a supplement; the standard deviation describes the fluctuation across training runs and is not a task-level confidence interval.
\begin{table*}[t]
\centering
\begin{tabular}{llrrrrr}
\toprule
Condition & Method & Seed 1 & Seed 2 & Seed 3 & Mean & Std.\ dev. \\
\midrule
Clean & A & 49.80 & 47.20 & 45.20 & 47.40 & 2.31 \\
Clean & C10 & 47.40 & 49.80 & 49.20 & 48.80 & 1.25 \\
E70H & A & 43.20 & 41.60 & 41.40 & 42.07 & 0.99 \\
E70H & C10 & 46.20 & 48.00 & 48.00 & 47.40 & 1.04 \\
T1 & A & 0.00 & 2.20 & 11.60 & 4.60 & 6.16 \\
T1 & C10 & 39.80 & 44.40 & 47.40 & 43.87 & 3.83 \\
T3 & A & 33.20 & 33.20 & 41.60 & 36.00 & 4.85 \\
T3 & C10 & 48.20 & 50.40 & 43.80 & 47.47 & 3.36 \\
\bottomrule
\end{tabular}
\caption{Per-seed results of the WebShop main-table conditions, all using the final iter99 checkpoint and 500 tasks. A is full-observation GRPO, and C10 is 10\% observation masking with next-response filtering; the codes are defined in Table~\ref{tab:perturbation_protocol}. Each value is the success rate (\%), and the standard deviation is the sample standard deviation over the three training seeds.}
\label{tab:webshop_seed_detail}
\end{table*}

\subsection{Per-task paired intervals of A and C10}
\label{sec:paired_all}

The per-task paired intervals of the main-table conditions are merged into Tables~\ref{tab:full_webshop}--\ref{tab:full_deepsearch}.
Among them, WebShop's E70H, T1, and T3 intervals are all positive, while the full-observation gain's interval crosses zero.
ALFWorld T3's $+5.22$-point interval is $[-1.49,11.94]$;
ScienceWorld's full-observation and T3 intervals also cross zero.
DeepSearch-MH E30A's interval is $[0.11,5.44]$.

All 105 non-Clean conditions are merged into Tables~\ref{tab:full_webshop}--\ref{tab:full_deepsearch}. See Appendix~\ref{sec:paired_refresh} for the supplementary evaluation conditions.

\subsection{Paired intervals of supplementary context-management conditions}
\label{sec:paired_refresh}
The supplementary context-management conditions of ALFWorld and DeepSearch-MH use the same final checkpoint as the main table. After checking task IDs, success flags, and aggregated counts per task, a task-level bootstrap with 20,000 resamples is performed. Table~\ref{tab:paired_refresh} also lists WebShop E30A, consistent with the main table.

\begin{table}[t]
\centering
\small
\begin{tabular}{llrr}
\toprule
Task & Condition & Difference & 95\% CI \\
\midrule
ALFWorld & B05K & +5.22 & [+0.00, +11.19] \\
DS-MH & B05K & +0.33 & [-2.33, +2.89] \\
ALFWorld & B1K & +7.46 & [+1.49, +13.43] \\
DS-MH & B1K & -0.44 & [-2.89, +2.11] \\
WebShop & E30A & +3.00 & [-1.20, +7.20] \\
ALFWorld & S1 & -0.75 & [-3.73, +2.24] \\
ALFWorld & S3 & -2.24 & [-6.72, +2.24] \\
DS-MH & S3 & -0.89 & [-3.44, +1.56] \\
ALFWorld & W1 & +47.01 & [+38.06, +55.97] \\
ALFWorld & W3 & +2.24 & [-4.48, +8.96] \\
\bottomrule
\end{tabular}
\caption{Success-rate difference C10$-$A (percentage points) and task-level pointwise intervals of the supplementary evaluation, all training seed 2. The codes are defined in Table~\ref{tab:perturbation_protocol}. DS-MH is the DeepSearch multi-hop set, and CI is the confidence interval.}
\label{tab:paired_refresh}
\end{table}

\section{Theoretical Derivations and Gradient Diagnostics}
\label{sec:theory_appendix}

\subsection{Derivation of the three-term decomposition}
\label{sec:derivation}
Fix the sampling batch, advantages, and masking pattern, and analyze the core surrogate objective of Section~\ref{sec:method_policy_update} at $\theta_0=\theta_{\mathrm{old}}$. For any fixed context $c$, the old-policy denominator has stopped gradient, so
\begin{equation}
\begin{aligned}
 r_\theta(y,c)&=\frac{\pi_\theta(y\mid c)}{\pi_{\theta_0}(y\mid c)},\\
 \nabla_\theta r_\theta(y,c)&=r_\theta(y,c)\nabla_\theta\log\pi_\theta(y\mid c).
\end{aligned}
\end{equation}
At the expansion point $r=1$ lies inside the clipping interval, so the gradient of a single surrogate term is $A\nabla_\theta\log\pi_{\theta_0}(y\mid c)$.
By the definition of $\delta v_u$ (Section~\ref{sec:method_analysis}), the gradients of the full and masked targets are respectively
\begin{equation}
\begin{aligned}
 g_F&=\sum_{u\in\mathcal I}\lambda_u^0 A_u v_u,\\
 g_M&=\sum_{u\in\mathcal K}\lambda_u^M A_u(v_u+\delta v_u).
\end{aligned}
\end{equation}
Splitting $\mathcal I$ into $\mathcal K$ and $\mathcal D$, and adding and subtracting $\lambda_u^0 A_uv_u$ for the retained targets, gives Eq.~\eqref{eq:gradient_decomposition}. This identity decomposition explains the change of the core surrogate gradient; optimizer preconditioning, extra correction weights, and data-distribution changes across independent training runs need separate consideration.

\subsection{Distillation term in the conditional expectation}
\label{sec:conditional_distillation}

Fix a full prefix $c$ and its masked view $\tilde c$, and let $q(y\mid c)$ be the frozen distribution of sampled tokens. Write $p_\theta^F(y)=\pi_\theta(y\mid c)$, $p_\theta^M(y)=\pi_\theta(y\mid\tilde c)$, and let $\psi_F=\nabla_\theta\log p_\theta^F$, $\psi_M=\nabla_\theta\log p_\theta^M$. Denote the product of this token's advantage, retention flag, and normalization coefficient as a random weight $W$, and define
\begin{equation}
\begin{aligned}
 w(y)&=\mathbb E[W\mid c,\tilde c,y],\\
 \bar w&=\mathbb E_{y\sim q}[w(y)].
\end{aligned}
\end{equation}
Here the conditioning fixes the current prefix and the masking already incurred, rather than the whole future trajectory. $q$, $w$, and $\bar w$ all have stopped gradient, and differentiation and summation can be exchanged. From $w=\bar w+(w-\bar w)$ and the derivative of the KL,
\begin{equation}
\begin{aligned}
 &\mathbb E_q[w(\psi_M-\psi_F)]\\
 &\quad=-\bar w\,\nabla_\theta\mathcal D_\theta
       +\mathbb E_q[(w-\bar w)(\psi_M-\psi_F)],\\
 &\mathcal D_\theta
   =D_{\mathrm{KL}}(q\Vert p_\theta^M)
    -D_{\mathrm{KL}}(q\Vert p_\theta^F).
\end{aligned}
\label{eq:conditional_distillation}
\end{equation}
When the expansion point satisfies $p_{\theta_0}^F=q$, the full-view KL gradient is zero, and the first term reduces to $-\bar w\nabla_\theta D_{\mathrm{KL}}(q\Vert p_\theta^M)$. For gradient ascent, when $\bar w>0$ this component points toward reducing the distillation KL; when $\bar w<0$ the direction reverses. The second term reflects the weight-dependent gradient change per action and generally cannot be ignored. If $W$ contains only the advantage, $\bar w$ is the expected advantage under the prefix; our actual coefficients also include filtering and trajectory-length normalization, so it cannot be directly replaced by the unweighted prefix advantage.

With parameter lag, $q$ need not equal the current full-view policy, so both KL terms in Eq.~\eqref{eq:conditional_distillation} should be kept.

\subsection{Logit form of the distillation and advantage-related terms}
\label{sec:logit_form}
Eq.~\eqref{eq:masked_distillation_covariance} can be written in logit form: let $z_M$ be the degraded policy's vocabulary logits and $p_M=\operatorname{softmax}(z_M)$, then
\begin{equation}
 \mathbb E_q[w(y)\nabla_{z_M}\log p_M(y)]
 =\bar w(q-p_M)+q\odot(w-\bar w),
\end{equation}
that is, a signed teacher-distribution matching direction plus an adjustment term that deviates by the task weight---the update does not simply copy the full-view distribution, and $w(y)$ comes from relative task outcomes and cannot be interpreted as a per-token correctness label. Correspondingly, let $\mathcal J_M=\partial z_M/\partial\theta$, let $\mathcal J_F$ be the full-view Jacobian, and set $v=q\odot(w-\bar w)$; then the cross-view parameter-gradient difference is $g_M-g_F=\bar w\mathcal J_M^\top(q-p_M)+(\mathcal J_M-\mathcal J_F)^\top v$: changing the context changes both the output distribution and the Jacobian from logits to parameters.

\subsection{A counterexample to cross-view transfer}
\label{sec:score_details}
The cross-view inner product $g_M^\top g_F$ can be positive, zero, or negative, so updating only the full view does not guarantee improvement of the degraded-view objective. A shared-parameter counterexample: a binary policy $\pi_\theta(1\mid c)=\sigma(\theta^\top f_c)$ with full-view and degraded-view features $f_F=(1,0)^\top$ and $f_M=(-1,1)^\top$, where at $\theta=0$ both views give $y=1$ probability $1/2$; for a unit positive-advantage target,
\begin{equation}
 g_F=\tfrac12(1,0)^\top,\qquad g_M=\tfrac12(-1,1)^\top,
\end{equation}
hence $g_M^\top g_F=-1/4$ while $\|g_M\|^2=1/2$: the full-view direction lowers the degraded target's log-probability at first order. This example only shows that no universal cross-view guarantee exists, and is not an empirical description of the true gradient distribution.

\subsection{Optimization background: a generic local ascent property of the core surrogate objective}
\label{sec:masked_improvement_proof}

The following is a standard gradient-ascent property (not a contribution of this paper): fix the data and masking pattern, let $J_M$ be the main text's core surrogate objective and $g_M=\nabla J_M(\theta_0)$; if $J_M$ is $L$-smooth near $\theta_0$ and the update segment stays in that neighborhood, then
\begin{equation}
\begin{aligned}
 &J_M(\theta_0+\eta g_M)-J_M(\theta_0)\\
 &\quad\ge\eta\left(1-\frac{L\eta}{2}\right)\|g_M\|^2,\quad 0<\eta<\frac{2}{L},\;g_M\ne0.
\end{aligned}
 \label{eq:masked_positive_bound}
\end{equation}
The bound does not depend on the advantage sign and does not include the effects of Adam, gradient clipping, or the implementation-layer probability correction.

\subsection{Measurement of the cross-view gradient cosine}
\label{sec:gradient_cosine}

\paragraph{Measurement targets.}
The measurement runs on WebShop, on the iter24/49/99 checkpoints of the Qwen3.5-4B baseline A (training seed 2) and their corresponding \texttt{rollout} trajectories; it is a fixed-trajectory diagnostic on the saved checkpoints, not a replay of training steps. Each batch has 16 tasks $\times$ 8 trajectories, 128 in total, and three batches span 48 distinct tasks.

\paragraph{Gradient definition.}
At the current checkpoint as the expansion point $\theta_0=\theta_{\mathrm{old}}$, compute the advantage-weighted log-probability gradient, which equals the core surrogate gradient when the probability ratio $r=1$ and clipping is inactive:
\begin{equation}
\begin{aligned}
 g_F^{\mathcal K}&=\frac1{B}\sum_i\frac{A_i}{\max(K_i,1)}\sum_{u\in\mathcal K_i}\nabla_\theta\log\pi_{\theta_0}(y_u\mid c_u),\\
 g_M^{\mathcal K}&=\frac1{B}\sum_i\frac{A_i}{\max(K_i,1)}\sum_{u\in\mathcal K_i}\nabla_\theta\log\pi_{\theta_0}(y_u\mid\tilde c_u),
\end{aligned}
\end{equation}
where $B=128$. It excludes TIS, KL, entropy, gradient clipping, and the optimizer update. Advantages are computed within the 8-trajectory task group by the group mean and sample standard deviation (stability term $10^{-6}$); zero-advantage trajectories do not participate in backpropagation. An exposed target is a retained target whose prefix contains a masked observation; targets whose prefix contains no masked observation satisfy $c_u=\tilde c_u$, so $g_M^{\mathcal K}-g_F^{\mathcal K}$ is exactly the difference of the two views' gradients on the exposed subset.

\paragraph{Computation setup.}
The cosine is computed over all text-path parameters, including the embedding, all text layers, and the output head, with no random projection or per-layer averaging; the forward and backward passes use BF16, per-trajectory gradients are accumulated in FP32, and dot products and norms are computed in FP64. The masking pattern is generated by the production code from seed 20261102, the trajectory identifier, and the observation position; the same trajectory shares the uniform numbers across $p=0.1$ and $0.2$, so the two masking sets are nested.

\begin{table}[t]
\centering
\small
\setlength{\tabcolsep}{4pt}
\begin{tabular}{lrrrr}
\toprule
\multirow{2}{*}{\centering {checkpoint}} & \multirow{2}{*}{\centering {$p$}
}& \multirow{2}{*}{\centering {exposed \%}} & \multicolumn{2}{c}{gradient cosine} \\
\cmidrule(lr){4-5}
 & & & \multicolumn{1}{c}{all retained} & \multicolumn{1}{c}{exposed only} \\
\midrule
iter24 & 0.1 & 6.5\%  & 0.920 & 0.234 \\
       & 0.2 & 20.8\% & 0.910 & 0.247 \\
iter49 & 0.1 & 32.5\% & 0.817 & 0.194 \\
       & 0.2 & 46.9\% & 0.470 & 0.171 \\
iter99 & 0.1 & 47.1\% & 0.816 & 0.279 \\
       & 0.2 & 60.5\% & 0.584 & 0.176 \\
\bottomrule
\end{tabular}
\caption{
Cosine similarity of the core gradients under full and masked contexts on baseline A. The retained target set and advantage weights are identical; only the conditioning context differs. ``exposed \%'' is the fraction of exposed tokens (retained tokens whose prefix contains a masked observation) among nonzero-advantage retained tokens; the ``all retained'' column is computed over all retained targets, and the ``exposed only'' column over the exposed tokens only. Measurements use Qwen3.5-4B on WebShop (training seed 2), with 128 trajectories (16 tasks $\times$ 8 samples) per setting and a single masking-pattern draw. Sample sizes and gradient norms are in Table~\ref{tab:gradient_cosine_details}.
}
\label{tab:gradient_cosine}
\end{table}

\begin{table*}[t]
\centering
\small
\setlength{\tabcolsep}{5pt}
\begin{tabular}{lrrrrrrrrr}
\toprule
 & & \multicolumn{2}{c}{Nonzero advantage} & \multicolumn{2}{c}{Retained tokens} & \multicolumn{3}{c}{Gradient norm} & \\
\cmidrule(lr){3-4}\cmidrule(lr){5-6}\cmidrule(lr){7-9}
Checkpoint & $p$ & Traj. & Groups & All & Exposed & $\lVert g_F^{\mathcal K}\rVert$ & $\lVert g_M^{\mathcal K}\rVert$ & $\lVert g_M^{\mathcal K}-g_F^{\mathcal K}\rVert$ & Repeat cos. \\
\midrule
iter24 & 0.1 & 48 & 6 & 7,086  & 459   & 2.7504 & 2.9963 & 1.1726 & 0.999960 \\
       & 0.2 & 48 & 6 & 6,398  & 1,329 & 2.7407 & 2.9704 & 1.2318 & 0.999960 \\
iter49 & 0.1 & 48 & 6 & 14,139 & 4,597 & 2.4069 & 2.7721 & 1.6061 & 0.999907 \\
       & 0.2 & 48 & 6 & 13,043 & 6,121 & 2.9049 & 5.1638 & 4.5845 & 0.999892 \\
iter99 & 0.1 & 32 & 4 & 12,296 & 5,789 & 5.3736 & 6.0845 & 3.5377 & 0.999845 \\
       & 0.2 & 32 & 4 & 11,235 & 6,792 & 6.7104 & 9.5208 & 7.8130 & 0.999849 \\
\bottomrule
\end{tabular}
\caption{Sample sizes, gradient norms, and numerical repeatability of the gradient-cosine measurement. Token counts include only the nonzero-advantage retained targets that actually contribute gradients, excluding tool tokens that serve only as input; ``exposed'' is the part whose prefix contains a masked observation. The repeated cosine is the gradient cosine of two independent computations of the same view, whose relative difference $\lVert g'-g\rVert/\lVert g\rVert$ is 0.89\%--1.77\%.}
\label{tab:gradient_cosine_details}
\end{table*}

\paragraph{Scope of the results.}
The cosine of two repeated computations of the same view is 0.99985--0.99996, far above the cross-view cosine, so the deviation in Table~\ref{tab:gradient_cosine} is not from numerical error. The measurement covers only one training seed and one masking draw per setting; in the iter99 batch only 4 task groups have nonzero advantage. We have not yet computed the fluctuation across multiple masking draws, or the cosine grouped by advantage sign or by the number of masked observations.
\section{Ablation and Behavior Analysis Supplement}
\label{sec:analysis_appendix}

\subsection{Component ablation summary in two environments}
Table~\ref{tab:ablation} summarizes the complete results of the four-group component ablation of Section~\ref{sec:analysis_ablation} in the two environments: WebShop (500 tasks) and ScienceWorld (300 tasks) are both three-seed means, using the final iter99 checkpoint.
\begin{table*}[t]
\centering
\small
\setlength{\tabcolsep}{5pt}
\renewcommand{\arraystretch}{1.12}
\begin{tabular}{llr rrrr rr r}
\toprule
 & & & \multicolumn{4}{c}{History omission} & \multicolumn{2}{c}{Context compression} & Feedback degradation \\
\cmidrule(lr){4-7}\cmidrule(lr){8-9}\cmidrule(lr){10-10}
Setting & Method & Clean & E70H & T1 & T3 & W1 & B05K & S1 & E30A \\
\midrule
WebShop & A   & 47.40 & 42.07 & 4.60  & 36.00 & 2.73  & 10.60 & 13.00 & 44.27 \\
{\footnotesize\color{black!55}4B} & S10 & 48.40 & 45.87 & 16.27 & 46.33 & 5.20  & 22.00 & 20.33 & 45.13 \\
             & M10 & 45.60 & 44.67 & 38.40 & 45.60 & 16.07 & 39.53 & 40.00 & 43.60 \\
             & C10 & \textbf{48.80} & \textbf{47.40} & \textbf{43.87} & \textbf{47.47} & \textbf{18.20} & \textbf{45.13} & \textbf{44.47} & \textbf{45.20} \\
\midrule
ScienceWorld & A   & 58.67 & 52.11 & 46.89 & 50.89 & 11.66 & 54.44 & 56.78 & 51.67 \\
{\footnotesize\color{black!55}4B} & S10 & 60.89 & \textbf{54.45} & 46.22 & 52.44 & 12.00 & 55.67 & 54.44 & \textbf{54.22} \\
                   & M10 & \textbf{61.22} & 25.00 & 20.33 & 37.56 & \textbf{17.00} & 46.44 & 55.22 & 19.67 \\
                   & C10 & 60.44 & \textbf{54.44} & \textbf{49.00} & \textbf{55.11} & 8.67 & \textbf{58.22} & \textbf{57.55} & 47.89 \\
\bottomrule
\end{tabular}
\caption{Task success rate (\%) of the component ablation, all using the final iter99 checkpoint, with the highest per group in bold. WebShop is the three-seed mean with 500 tasks per seed; ScienceWorld is the three-seed mean with 300 tasks per seed. A is full-observation GRPO, S10 filters the next response only, M10 masks tool observations only, and C10 uses both. The codes are defined in Table~\ref{tab:perturbation_protocol}; WebShop per-seed results are in Table~\ref{tab:ablation_per_seed}, and ScienceWorld per-seed results are in Table~\ref{tab:ablation_per_seed_sw}.}
\label{tab:ablation}
\end{table*}

\subsection{Per-seed results of the component ablation}
Table~\ref{tab:ablation_per_seed} lists, per seed, the success rate of the WebShop 4B four-group ablation (500 tasks per row, iter99), supporting the three-seed mean in Table~\ref{tab:ablation}. Table~\ref{tab:ablation_per_seed_sw} lists the corresponding per-seed results on ScienceWorld (300 tasks per row, iter99).
\begin{table*}[t]
\centering\small
\begin{tabular}{llrrrrrrr}
\toprule
Seed & Method & Clean & E70H & T1 & T3 & W1 & B05K & S1 \\
\midrule
1 & A & 49.80 & 43.20 & 0.00 & 33.20 & 0.00 & 4.20 & 9.20 \\
1 & S10 & 48.00 & 45.40 & 20.80 & 44.40 & 0.60 & 24.60 & 27.60 \\
1 & M10 & 42.00 & 44.00 & 41.00 & 43.00 & 18.60 & 41.40 & 41.80 \\
1 & C10 & 47.40 & 46.20 & 39.80 & 48.20 & 24.20 & 41.60 & 40.00 \\
2 & A & 47.20 & 41.60 & 2.20 & 33.20 & 0.00 & 8.40 & 13.20 \\
2 & S10 & 50.60 & 46.80 & 10.60 & 47.80 & 2.80 & 19.00 & 12.60 \\
2 & M10 & 49.60 & 46.60 & 44.80 & 49.00 & 20.20 & 45.00 & 46.60 \\
2 & C10 & 49.80 & 48.00 & 44.40 & 50.40 & 18.20 & 45.00 & 44.40 \\
3 & A & 45.20 & 41.40 & 11.60 & 41.60 & 8.20 & 19.20 & 16.60 \\
3 & S10 & 46.60 & 45.40 & 17.40 & 46.80 & 12.20 & 22.40 & 20.80 \\
3 & M10 & 45.20 & 43.40 & 29.40 & 44.80 & 9.40 & 32.20 & 31.60 \\
3 & C10 & 49.20 & 48.00 & 47.40 & 43.80 & 12.20 & 48.80 & 49.00 \\
\bottomrule
\end{tabular}
\caption{Per-seed success rate (\%) of the WebShop 4B four-group ablation, 500 tasks per row, iter99. The A/S10/M10/C10 definitions are as in Table~\ref{tab:ablation}; the codes are defined in Table~\ref{tab:perturbation_protocol}.}
\label{tab:ablation_per_seed}
\end{table*}
\begin{table*}[t]
\centering\small
\begin{tabular}{llrrrrrrrr}
\toprule
Seed & Method & Clean & E70H & T1 & T3 & W1 & B05K & S1 & E30A \\
\midrule
1 & A & 55.33 & 41.33 & 36.00 & 40.33 & 1.33 & 45.33 & 50.33 & 45.00 \\
1 & S10 & 60.67 & 58.00 & 50.33 & 57.33 & 4.33 & 57.33 & 56.33 & 59.00 \\
1 & M10 & 62.67 & 26.00 & 25.00 & 37.67 & 32.00 & 48.00 & 59.00 & 17.33 \\
1 & C10 & 58.00 & 57.00 & 52.33 & 52.67 & 4.00 & 56.67 & 53.00 & 50.67 \\
\midrule
2 & A & 63.67 & 56.33 & 48.67 & 55.67 & 11.33 & 58.00 & 60.67 & 51.67 \\
2 & S10 & 59.33 & 50.67 & 44.33 & 48.00 & 16.00 & 54.67 & 54.33 & 50.67 \\
2 & M10 & 55.67 & 21.67 & 12.00 & 40.67 & 5.00 & 47.00 & 52.33 & 17.67 \\
2 & C10 & 66.00 & 63.33 & 54.33 & 60.67 & 16.00 & 63.33 & 66.33 & 58.33 \\
\midrule
3 & A & 57.00 & 58.67 & 56.00 & 56.67 & 22.33 & 60.00 & 59.33 & 58.33 \\
3 & S10 & 62.67 & 54.67 & 44.00 & 52.00 & 15.67 & 55.00 & 52.67 & 53.00 \\
3 & M10 & 65.33 & 27.33 & 24.00 & 34.33 & 14.00 & 44.33 & 54.33 & 24.00 \\
3 & C10 & 57.33 & 43.00 & 40.33 & 52.00 & 6.00 & 54.67 & 53.33 & 34.67 \\
\bottomrule
\end{tabular}
\caption{Per-seed success rate (\%) of the ScienceWorld 4B four-group ablation, 300 tasks per row, iter99; the three-seed mean of these rows is reported in Table~\ref{tab:ablation}. The A/S10/M10/C10 definitions are as in Table~\ref{tab:ablation}; the codes are defined in Table~\ref{tab:perturbation_protocol}.}
\label{tab:ablation_per_seed_sw}
\end{table*}

\subsection{Paired intervals of C10 and M10}
Fix the trained model, and perform a task-level paired bootstrap with 20,000 resamples; for the three-seed aggregate the whole group of three results of the same task is retained. The following are pointwise 95\% intervals (see Section~\ref{sec:statistics_interpretation} for the statistical convention).
\begin{table}[t]
\centering\small
\begin{tabular}{lrr}
\toprule
Condition & C10$-$M10 & 95\% CI \\
\midrule
Clean & +3.20 & [+1.07, +5.40] \\
E70H & +2.73 & [+0.53, +5.00] \\
T1 & +5.47 & [+3.20, +7.73] \\
T3 & +1.87 & [-0.33, +4.00] \\
W1 & +2.13 & [+0.40, +3.87] \\
B05K & +5.60 & [+3.33, +7.87] \\
S1 & +4.47 & [+2.20, +6.80] \\
\bottomrule
\end{tabular}
\caption{Success-rate difference (percentage points) and task-level paired intervals of C10 relative to M10 for three WebShop seeds. The C10/M10 definitions are as in Table~\ref{tab:ablation}; the codes are defined in Table~\ref{tab:perturbation_protocol}.}
\label{tab:weekend_paired}
\end{table}

\subsection{Complete results of the masking-probability comparison}
\begin{figure}[t]
\centering
\includegraphics[width=\columnwidth]{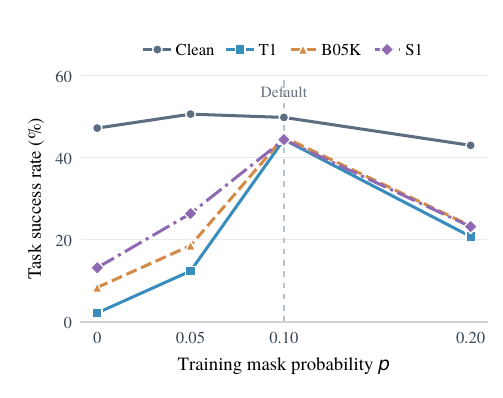}
\caption{Sensitivity to the observation masking probability. WebShop 4B, training seed 2; each configuration uses the final iter99 checkpoint and is evaluated on the same 500 tasks. The x-axis is the masking probability $p$ per candidate tool observation during training. $p=0$ is standard GRPO; the other configurations use both observation masking and next-response filtering. The vertical dashed line marks the default configuration $p=0.1$. Condition definitions are in Table~\ref{tab:perturbation_protocol}.}
\label{fig:mask_sensitivity}
\end{figure}

Table~\ref{tab:p_sensitivity} and Figure~\ref{fig:mask_sensitivity} give the complete results of the masking-probability comparison of Section~\ref{sec:mask_sensitivity} (WebShop 4B seed 2, 500 tasks, iter99); A, C05, C10, and C20 correspond to $p=0,0.05,0.1,0.2$, and all but A enable next-response filtering.
\begin{table*}[t]
\centering
\small
\begin{tabular}{lrrrrrrrr}
\toprule
Method & Clean & E70H & T1 & T3 & W1 & B05K & S1 & E30A \\
\midrule
A & 47.20 & 41.60 & 2.20 & 33.20 & 0.00 & 8.40 & 13.20 & 43.80 \\
C05 & 50.60 & 46.80 & 12.40 & 47.40 & 9.80 & 18.60 & 26.40 & 44.40 \\
C10 & 49.80 & 48.00 & 44.40 & 50.40 & 18.20 & 45.00 & 44.40 & 46.80 \\
C20 & 43.00 & 39.60 & 20.80 & 42.20 & 6.20 & 23.40 & 23.20 & 40.00 \\
\bottomrule
\end{tabular}
\caption{Masking-probability comparison on WebShop 4B seed 2, iter99, 500-task success rate (\%). A corresponds to $p=0$, and C05/C10/C20 to $p=0.05/0.1/0.2$, all with next-response filtering. The codes are defined in Table~\ref{tab:perturbation_protocol}.}
\label{tab:p_sensitivity}
\end{table*}

\subsection{Retention rate on tasks jointly successful under full observation}
\label{sec:common_clean_appendix}

To separate full-observation ability from degraded performance, we fix the checkpoint and, on the intersection of tasks where both A and C10 succeed under full observation, compute the fraction that still succeeds after degradation. This analysis reuses the per-task records of the existing online evaluations, checking 48 evaluation groups and 22,672 records in total, with per-task success counts consistent with the source summaries. The task intersection is constructed per training seed, and the appearance of the same task under different seeds is not treated as independent samples.

\begin{table*}[t]
\centering
\small
\begin{tabular}{llrrrr}
\toprule
Task / seed & Perturbation & Jointly successful & A retained & C10 retained & Retention A / C10 (\%) \\
\midrule
WebShop / 1 & T1 & 195 & 0 & 161 & 0.00 / 82.56 \\
WebShop / 2 & T1 & 184 & 11 & 158 & 5.98 / 85.87 \\
WebShop / 3 & T1 & 177 & 41 & 154 & 23.16 / 87.01 \\
ScienceWorld / 2 & E30A & 169 & 132 & 146 & 78.11 / 86.39 \\
DeepSearch-MH / 2 & E30A & 306 & 243 & 257 & 79.41 / 83.99 \\
ALFWorld / 2 & T3 & 130 & 114 & 122 & 87.69 / 93.85 \\
\bottomrule
\end{tabular}
\caption{Success retention of tasks successful under full observation for both groups, under degraded observation. The codes are defined in Table~\ref{tab:perturbation_protocol}. A is full-observation GRPO, and C10 is 10\% observation masking with next-response filtering.}
\label{tab:common_clean_retention}
\end{table*}

Among the other checked conditions, ALFWorld's E70H retention changes from 96.92\% to 95.38\%, and T1 from 90.00\% to 88.46\%; WebShop seed 3's E70H and T3, and DeepSearch-MH's E70H and T1, also do not improve on this subset. In these conditions A's own degradation is small, consistent with the observation of Section~\ref{sec:score_mechanism}.

\subsection{Actual training exposure}
\label{sec:exposure_analysis}

\paragraph{Actual exposure far exceeds the nominal probability.}
Masking persists within a trajectory, so a small per-observation probability accumulates over the history. Let $N_t$ be the number of earlier candidate observations before response $t$, and $e_t\in\{0,1\}$ indicate whether the immediately preceding observation is maskable; the probability that this response is retained and its prefix contains a masked observation is
\begin{equation}
 P_t^{\mathrm{expose}}=(1-p)^{e_t}\bigl[1-(1-p)^{N_t}\bigr].
\label{eq:cpu_expected_exposure}
\end{equation}
At $p=0.1$ and $e_t=1$, $N_t=5$ and $10$ already give probabilities of 36.9\% and 58.6\%. The full 300 update records of the three C10 training runs confirm this accumulation: 27.20--29.01\% of retained nonzero-advantage targets lie in a degraded context, filtering removes only 8.50--9.66\%, and 62.71--68.41\% of trajectories draw no mask at all. Thus $p=0.1$ trades a small amount of deletion for sufficient degraded-context training of long-history responses. The masking-probability comparison is based on a single training seed; the exposure statistics cover three training seeds, confirming that this configuration indeed produces degraded-context training objectives (Section~\ref{sec:exposure_appendix}).

\subsection{Training exposure statistics}
\label{sec:exposure_appendix}

\begin{table}[t]
\centering
\small
\begin{tabular}{crrr}
\toprule
Seed & Deletion rate (\%) & Exposure rate (\%) & $I_i/K_i$ \\
\midrule
1 & 9.66 & 28.48 & 1.161 \\
2 & 8.50 & 27.20 & 1.101 \\
3 & 8.69 & 29.01 & 1.107 \\
\bottomrule
\end{tabular}
\caption{Target filtering and valid masking exposure of WebShop C10. The deletion rate uses the nonzero-advantage target tokens before filtering as the denominator; the exposure rate uses the retained nonzero-advantage targets as the denominator. $I_i$ is the number of effective targets before filtering, and $K_i$ the number of retained targets; $I_i/K_i$ is the trajectory mean over nonzero-advantage trajectories with $K_i>0$, including trajectories with ratio 1.}
\label{tab:webshop_signal}
\end{table}

The statistics cover all 300 updates and 38,400 trajectories of the three C10 runs. We reconstruct response boundaries from the saved sequences and loss masks, checking the filtered-turn indices and effective token counts item by item; termination separators that are manually padded and do not originally participate in the loss are not counted as filtered targets. Let $q_{i,t,j}(M)$ indicate whether a token's input prefix contains at least one masked tool observation; the within-trajectory exposure fraction is
\begin{equation}
 \rho_i(M)=\frac{\sum_{t,j}s_{i,t,j}(M)q_{i,t,j}(M)}{\max(K_i(M),1)}.
\label{eq:mask_exposure}
\end{equation}
The overall exposure rate in the table is aggregated over tokens, not the equal-weight mean of the per-trajectory $\rho_i$. The deletion rate of positive-advantage targets is 8.13\%--9.81\%, and that of negative-advantage targets is 8.79\%--9.53\%, so filtering acts on both the reinforcement and suppression signals. Eq.~\eqref{eq:cpu_expected_exposure} gives the expectation of the unnormalized count on a fixed trajectory; if turn $t$ has $n_t$ base effective tokens, the expected number of exposed tokens is $\sum_t n_tP_t^{\mathrm{expose}}$.

\paragraph{Supplementary check for DeepSearch.}
For DeepSearch seed-2 C10, the deletion rate of nonzero-advantage targets is 8.88\% and the exposure rate of retained targets is 14.77\%. This run has 100 updates and 12,800 trajectories, of which 3,080 have nonzero advantage. Of the 1,056,741 positive-advantage target tokens, 91,370 are deleted (8.65\%); of the 1,560,382 negative-advantage tokens, 140,971 are deleted (9.03\%); and of the 2,384,782 retained nonzero-advantage targets, 352,284 lie under a prefix containing a masked observation. The trajectory mean of $I_i/K_i$ is 1.260. This check targets the mixed training data, distinct from the 900-question multi-hop evaluation set.

\subsection{Log-probability difference diagnostics}
\label{sec:logprob_proxy}
The table below comes from five training batches of DeepSearch seed-2 C10, covering all advantage signs. Define $\hat\ell=\log p_{\mathrm{masked\ rescore}}-\log p_{\mathrm{generation}}$, in nat/token. No same-path rescoring is done for the full view here, so this quantity includes both the context change and the execution-path difference, and is not treated as a pure $\ell$ or gradient magnitude. Trajectories differ across checkpoints, so the horizontal change does not constitute evidence of dependency change on a fixed sample.
\begin{table*}[t]
\centering
\begin{tabular}{llrrrr}
\toprule
Update & Target class & Token count & Mean & 1st percentile & 99th percentile \\
\midrule
0 & Retained, unexposed & 64,790 & -0.00035 & -0.1072 & 0.1033 \\
0 & Retained, masked prefix & 10,623 & -0.01129 & -0.4983 & 0.3701 \\
0 & Filtered (next-response) & 5,471 & -0.17065 & -4.1197 & 0.9655 \\
24 & Retained, unexposed & 79,731 & -0.00039 & -0.0998 & 0.0931 \\
24 & Retained, masked prefix & 14,643 & -0.01690 & -0.7366 & 0.3773 \\
24 & Filtered (next-response) & 9,283 & -0.22619 & -5.9409 & 0.8066 \\
49 & Retained, unexposed & 67,146 & -0.00019 & -0.0953 & 0.0917 \\
49 & Retained, masked prefix & 20,742 & -0.01244 & -0.5809 & 0.3665 \\
49 & Filtered (next-response) & 10,739 & -0.27650 & -7.2800 & 0.7137 \\
74 & Retained, unexposed & 99,499 & -0.00042 & -0.0995 & 0.0946 \\
74 & Retained, masked prefix & 16,680 & -0.01946 & -0.6758 & 0.3633 \\
74 & Filtered (next-response) & 11,189 & -0.21546 & -5.8357 & 0.7061 \\
99 & Retained, unexposed & 73,508 & -0.00030 & -0.0940 & 0.0900 \\
99 & Retained, masked prefix & 4,050 & -0.03543 & -1.1297 & 0.4499 \\
99 & Filtered (next-response) & 3,052 & -0.34262 & -7.3996 & 0.9638 \\
\bottomrule
\end{tabular}
\caption{Probability-difference distribution in existing logs. The percentiles reflect the token distribution, not parameter-estimated confidence intervals; retained targets that see no masking provide a diagnostic reference for the execution-path difference.}
\end{table*}

\subsection{Statistical convention of the per-task paired behavior analysis}
\label{sec:paired_behavior_details}
This analysis only reads the six existing WebShop T1 runs (A/C10, three seeds each), generating no new trajectories and performing no model forward pass. Each run has 500 distinct task IDs, with the task-ID sets identical. The success flags, action counts, stop reasons, response counts, and repeated-call counts of all 3,000 trajectories are consistent with the previous behavior audit; the raw file hashes and per-task statistical records are retained with the reproduction materials. Table~\ref{tab:paired_behavior} groups the 1,500 task--seed pairs by outcome.

A repeated call is judged by the tool name and arguments of the first parseable tool call in each turn, with case unified before comparison. Only when two adjacent turns both contain a call with the same signature is it counted as one repetition. The ``has repetition'' fraction of a full trajectory uses the number of trajectories as the denominator; the equal-length-prefix repetition rate uses the sum of adjacent response positions within the commonly truncated length of each pair as the denominator. The latter is position-weighted, not the equal-weight mean of per-trajectory repetition rates. The same task appears under three seeds, so this section provides only descriptive statistics and does not test them as independent tasks.

\begin{table}[t]
\centering
\small
\setlength{\tabcolsep}{3pt}
\begin{tabular}{lrrr}
\toprule
Group & Number & Repetition rate & Turn exhaustion \\
 & & A / C10 (\%) & A / C10 (\%) \\
\midrule
C10-only success & 601 & 24.28 / 0.96 & 94.68 / 0.00 \\
A-only success & 12 & 0.00 / 0.00 & 0.00 / 50.00 \\
Both success & 57 & 1.44 / 0.00 & 0.00 / 0.00 \\
Both fail & 830 & 37.70 / 34.36 & 88.43 / 27.23 \\
\bottomrule
\end{tabular}
\caption{Per-task paired behavior (A vs C10) on WebShop T1, grouped by outcome. There are 1,500 task--seed pairs across three training seeds. The equal-length-prefix repetition rate counts adjacent responses only within the shorter trajectory of each pair; a repetition means two adjacent turns with the same tool name and arguments. Per-seed rates are in Table~\ref{tab:paired_behavior_seeds}.}
\label{tab:paired_behavior}
\end{table}

\begin{table}[t]
\centering
\small
\begin{tabular}{llrrr}
\toprule
Seed & Group & Pairs & A (\%) & C10 (\%) \\
\midrule
1 & C10-only success & 199 & 11.03 & 1.68 \\
1 & Both fail & 301 & 32.72 & 61.32 \\
2 & C10-only success & 211 & 25.76 & 1.14 \\
2 & Both fail & 278 & 30.90 & 27.82 \\
3 & C10-only success & 191 & 34.32 & 0.13 \\
3 & Both fail & 251 & 51.35 & 8.08 \\
\bottomrule
\end{tabular}
\caption{Equal-length-prefix adjacent repetition rates of the C10-only-success and both-fail groups. The C10-only-success group is lower on all three seeds, while the both-fail group's direction differs. A is full-observation GRPO, and C10 is 10\% observation masking with next-response filtering. The A/C10 columns are the adjacent repeated-call rates of equal-length prefixes, not success rates.}
\label{tab:paired_behavior_seeds}
\end{table}

For training seed 2 alone, 94.00\% of A's episodes exhaust the turn limit and 61.00\% contain adjacent repeated calls, versus 12.60\% and 14.60\% for C10 (500 episodes per method). The equal-length-prefix repetition rates aggregated over all pairs are 33.61\% for A and 25.27\% for C10, using the same 8,677 adjacent positions. This check gives each pair the same counting opportunity, but does not make the states reached or actions chosen by the two sides identical, nor does it remove the confounding from task difficulty, policy differences, and post-hoc grouping. Thus ``new successes accompany fewer repeated operations'' is a conclusion supported by this analysis, but the causal contribution of reduced repetition to the success-rate gain cannot be computed from it.

\end{document}